\documentclass[]{rtp_tech_report}

\newcommand{\method}{GIFGen\xspace}
\newcommand{\bench}{GIFGen-Bench\xspace}

\definecolor{dimMcat}{HTML}{A9DCE0}\definecolor{dimM}{HTML}{C4E7EA}  
\definecolor{dimScat}{HTML}{C6B8DA}\definecolor{dimS}{HTML}{D3C8E3}  
\definecolor{dimRcat}{HTML}{DEB1C5}\definecolor{dimR}{HTML}{E6C0D0}  
\definecolor{dimHcat}{HTML}{E7CBAE}\definecolor{dimH}{HTML}{EED9C2}  
\newcommand{\dimtag}[2]{{\setlength{\fboxsep}{1pt}\colorbox{dim#1}{\vphantom{Ag}#2}}}
\newcommand{\dimnamefont}{\bfseries\itshape}  
\newcommand{\dimcategory}[2]{\par\noindent\textbullet~\dimtag{#1cat}{\bfseries #2.}\hspace{0.5em}\ignorespaces}
\makeatletter
\newcommand{\dimid}[1]{\expandafter\dimtag\expandafter{\@car#1\@nil}{#1}}
\makeatother
\newcommand{\dimitem}[2]{\par\noindent{\bfseries\dimid{#1}}~{\dimnamefont #2.}\hspace{0.5em}\ignorespaces}

\newcommand{\poolitem}[1]{\par\noindent{\dimnamefont #1.}\hspace{0.5em}\ignorespaces}

\titlespacing*{\paragraph}{0pt}{\parskip}{0.5em}

\definecolor{agentcol}{HTML}{E4F0F4}  
\newcommand{\rothead}[1]{\rotatebox{90}{#1\hspace{3pt}}}
\newcommand{\modellogo}[1]{\raisebox{-0.2\height}{\includegraphics[height=7pt]{logos/models/#1}}}  
\newcolumntype{N}{c}
\newcolumntype{G}{>{\columncolor{agentcol}}c}
\newcommand{\best}[1]{{\bfseries #1}}
\newcommand{\second}[1]{\underline{#1}}

\newcommand{\yes}{\ding{51}}
\newcommand{\no}{{\color{black!35}\ding{55}}}

\usepackage{fvextra}
\DefineVerbatimEnvironment{PromptText}{Verbatim}{breaklines,breaksymbolleft={},fontsize=\footnotesize}
\newtcolorbox{promptbox}[1]{enhanced,breakable,colback=black!2,colframe=black!25,boxrule=0.4pt,arc=1.5pt,
  left=5pt,right=5pt,top=3pt,bottom=3pt,title={#1},fonttitle=\small,coltitle=black,colbacktitle=black!7,
  toptitle=1pt,bottomtitle=1pt,before skip=4pt,after skip=8pt}
\DeclareUnicodeCharacter{2192}{\ensuremath{\rightarrow}}
\DeclareUnicodeCharacter{2212}{\ensuremath{-}}

\title{Can Image Models Animate on Cue? A Benchmark and Agentic Workflow for GIF Generation}

\author{%
\parbox{\dimexpr\textwidth-0.5pt}{\centering
Maohua Li$^{1,2,3}$,
Qirui Li$^{3,4}$,
Peng Chen$^{3,4}$,
Yiduo Li$^{3}$,
Hanlin Tang$^{\dagger,3}$,\\
Yixuan Xu$^{3}$,
Kan Liu$^{3}$,
Tao Lan$^{3}$,
Shao-Qun Zhang$^{1,2,\S}$
}}

\affiliation{%
\parbox{\dimexpr\textwidth-0.5pt}{\centering\fontfamily{cmss}\mdseries\selectfont\small
$^1$National Key Laboratory for Novel Software Technology, Nanjing University, China\\
$^2$School of Intelligent Science and Technology, Nanjing University, China\\
$^3$RTP, Alibaba, China\\
$^4$College of Computer Science and Technology, Zhejiang University, China
}}
\renewcommand{\contributionlist}{\vspace{-4mm}}

\newcommand{\authorfootnotes}{%
  \begin{NoHyper}%
  \renewcommand{\thefootnote}{}%
  \footnotetext{\textsuperscript{$\dagger$}Project lead \quad\textsuperscript{\S}Corresponding author}%
  \end{NoHyper}%
}
\checkdata[E-mail]{\{limaohua, zhangsq\}@lamda.nju.edu.cn}
\checkdata[Code]{\url{https://github.com/Met4physics/GIFGen}}

\abstract{
Image models can now animate: they draw the frames of a motion on one sprite sheet, which is cut into frames and played as a GIF.
Existing benchmarks, however, score single images, a few key states of a process, or continuous video, not whether such frames form the requested animation.
We introduce \bench, to our knowledge the first benchmark built specifically for GIF generation with image models.
Its 205 cases start from a text prompt, a still image, or an existing GIF, and its 19 dimensions cover motion control and temporal quality, storyboard and frame structure, reference adherence and fidelity, and long sequences.
We evaluate 16 image models and find that good frames do not ensure controlled motion: nine of the 11 proprietary models score above 80 on cross-frame consistency, but none exceeds 68.9 on loop continuity.
Long sequences hurt motion more than consistency, and open-weight models lag most in planning and motion.
We therefore propose \method, an agentic workflow that plans the action of every frame, cuts the sheet at the detected joins between its cells, and reviews and repairs the resulting GIF, without modifying the image model.
\method raises the overall score of all ten models we apply it to, by 8.1 points on average and by 11.4 points for the open-weight ones.
}

\begin{document}

\maketitle
\authorfootnotes

\section{Introduction}
\label{sec:intro}

Image models can now animate.
They draw the frames of a motion together in a grid~\citep{lee2024grid,wan2025grid}, and the resulting sprite sheet is cut into frames and played as a GIF.
GPT Image~2.6 already returns finished GIFs this way~\citep{openai2026images26}.
Yet a sheet of good-looking frames does not guarantee a good animation.
Each frame may look right on its own while the subject jumps between frames, a fixed camera drifts, or the action stops before its last step.

A GIF request works like a cue sheet: it states what moves, what stays still, how many frames there are, how long each one is shown, and whether playback loops.
One request in our benchmark, for example, asks for a tumbleweed that rolls across a desert road in nine frames of 200\,ms, seen from a fixed camera, and leaves the road empty at the end.
To animate on cue, a model has to make the motion follow the request, fit the action into the given frames, keep the subject and any input faithful, and sustain all of this as the frame count grows.
Existing benchmarks cover these requirements only in part (\Cref{tab:bench_comparison}).
Image benchmarks judge a single picture~\citep{ghosh2023geneval,huang2023t2icompbench,li2026qwenimagebench} or a few key states of a process~\citep{tian2025envision,wu2026imagetime}, and video benchmarks judge motion and consistency over continuous footage~\citep{huang2024vbench,liu2024evalcrafter}.
Neither checks whether an action fits its frame budget or whether the last frame leads back to the first.

We introduce \bench, a benchmark for GIF generation with image models (\Cref{fig:bench_composition}).
Its 205 cases start from a text prompt, a still image to animate, or an existing GIF to edit, and request 6 to 24 frames.
Its 19 dimensions form four categories that follow the requirements above: motion control and temporal quality, storyboard and frame structure, reference adherence and fidelity, and long sequences.
A VLM judge scores each GIF against criteria written for its case, and landmark tracking, frame interpolation, and optical flow complement it on camera stability and continuity.

We evaluate 16 image models, 11 proprietary and 5 open-weight, and report three main findings.
First, good frames do not ensure controlled motion: Nano Banana 2.1 scores 95.8 on photorealistic fidelity but 25.0 on fixed-camera stability.
Second, long sequences hurt motion more than consistency: the average motion continuity of the proprietary models falls from 75.9 to 59.2 on long sequences, while their cross-frame consistency falls by less than 8 points.
Third, open-weight models lag most in planning and motion: they trail the proprietary models by 33.8 points on frame-budget adaptation but by only 7.7 points on cross-frame consistency.

These findings suggest that image models need more help with planning and checking an animation than with drawing it.
We therefore propose \method, an agentic workflow that turns an image model into a GIF generator without modifying the model (\Cref{fig:agent_workflow}).
\method plans the action of every frame before the sheet is drawn, cuts the sheet at the detected joins between its cells, and reviews the GIF frame by frame to decide whether to cut, encode, or draw it again.
It raises the overall score of all ten models we apply it to, by 8.1 points on average and by 11.4 points for the open-weight ones.
With \method, the open-weight MiniMax H3 Image rises from 50.8 to 71.5, on par with GPT Image 2.5 Flare used directly (71.5).

Our contributions are as follows:
\begin{itemize}[leftmargin=1.5em,itemsep=2pt,topsep=2pt]
\item We introduce \bench, to our knowledge the first benchmark built specifically for GIF generation with image models, with 205 cases and 19 dimensions.
\item We evaluate 16 image models and show where they fall short: in controlling motion, in planning frames, and in sustaining both over long sequences.
\item We propose \method, an agentic workflow that plans, reviews, and repairs GIFs, and show that it improves both proprietary and open-weight models without modifying them.
\end{itemize}

\section{Related Work}

An extended discussion of related work is provided in \Cref{app:related_work}.

\paragraph{Animation Generation.}
One common approach to animation generation uses video generation models to synthesize short clips~\citep{ho2022video,guo2024animatediff} or animate still images~\citep{xing2024dynamicrafter}.
This line of work includes text-guided motion generation~\citep{hu2022makeitmove,wang2025motif}, animated stickers~\citep{yan2024animatedstickers}, and seamless loops~\citep{wang2024loopanimate}.
Approaches built on image generation models instead generate individual frames by varying the motion magnitude~\citep{kandala2024pix2gif} or draw several frames together in a grid~\citep{lee2024grid,wan2025grid}.
GPT Image~2.6 generates GIFs of unprecedented quality with an image model, using an agentic flow that transforms sprite sheets into GIFs~\citep{openai2026images26}.
Our agent brings its prompt-to-GIF capability to open-source image models, turning a motion description into a complete GIF.

\paragraph{Evaluation of Visual Generation.}
Text-to-image benchmarks rate image quality and prompt alignment through side-by-side human comparisons~\citep{saharia2022imagen} or trained judges that also score aesthetics, real-world fidelity, and creativity~\citep{li2026qwenimagebench}.
Compositional benchmarks check whether the objects, counts, attributes, and relations requested in a prompt appear in the image~\citep{ghosh2023geneval,kamath2025geneval2,huang2023t2icompbench,huang2025t2icompbenchplus}, even for long, dense prompts~\citep{hu2024ella}.
Video benchmarks extend these checks to generated clips~\citep{li2024genaibench,liu2023fetv,liu2024evalcrafter} and add criteria for how content changes over time, from subject consistency to physical plausibility~\citep{huang2024vbench,huang2026vbenchplus,liao2024devil,han2025videobench,zheng2025vbench2}.
Others test whether motion follows the prompt, including each subject's action~\citep{sun2025t2vcompbench}, state changes~\citep{feng2025tcbench}, and the animation of a given image~\citep{wang2025motif} or vector graphic~\citep{ma2026motiongraphicsbench}.
More specialized video benchmarks cover character animation~\citep{wu2026animationbench}, keyframe-conditioned generation~\citep{tang2026keyframecompass}, and video editing~\citep{gao2026vefxbench}.
Closest to our setting, Envision~\citep{tian2025envision} and ImageTime~\citep{wu2026imagetime} test whether image models can draw four ordered stages of a process, but neither plays them as an animation.
To our knowledge, \bench is the first benchmark built specifically for GIF generation with image models.
As \Cref{tab:bench_comparison} shows, it is also the only one that scores whether the last frame leads back to the first, and the only one for image models that compares scores across sequence lengths.

\begin{table}[t]
\centering
\footnotesize
\setlength{\tabcolsep}{3.6pt}
\caption{Comparison of \bench with related benchmarks. -- marks a frame count that the request does not set, and Length means that scores are compared across sequence lengths.}
\label{tab:bench_comparison}
\begin{tabular}{@{}llcccccccc@{}}
\toprule
& & & \multicolumn{2}{c}{Input beyond text} & \multicolumn{5}{c}{Scored aspects} \\
\cmidrule(lr){4-5}\cmidrule(l){6-10}
Benchmark & Model & Frames & Image & Video/GIF & Motion & Camera & Order & Length & Loop \\
\midrule
MotionGraphicsBench~\citep{ma2026motiongraphicsbench} & Language & -- & \yes & \no & \yes & \no & \yes & \no & \no \\
AnimationBench~\citep{wu2026animationbench} & Video & -- & \yes & \no & \yes & \yes & \no & \no & \no \\
KeyFrame-Compass~\citep{tang2026keyframecompass} & Video & -- & \yes & \no & \no & \yes & \yes & \yes & \no \\
VEFX-Bench~\citep{gao2026vefxbench} & Video & -- & \no & \yes & \yes & \yes & \no & \no & \no \\
Envision~\citep{tian2025envision} & Image & 4 & \no & \no & \no & \no & \yes & \no & \no \\
ImageTime~\citep{wu2026imagetime} & Image & 4 & \yes & \no & \yes & \no & \yes & \no & \no \\
\midrule
\rowcolor{agentcol}
{\bfseries \bench} & Image & 6--24 & \yes & \yes & \yes & \yes & \yes & \yes & \yes \\
\bottomrule
\end{tabular}
\end{table}

\paragraph{Agentic Workflows for Visual Generation.}
Image generation agents retrieve text and reference images before synthesis~\citep{feng2026gensearcher}, inspect drafts to guide the next round of generation~\citep{yang2024idea2img,jiang2026genagent,liu2026generationnavigator}, or select editing tools to correct discrepancies between the image and the prompt~\citep{wang2024genartist}.
For video, agents plan object layouts across scenes~\citep{lin2024videodirectorgpt} or break a goal into a sequence of actions that guide clip generation~\citep{yang2026spiral,huang2023freebloom,hong2023direct2v}.
Feedback on generated clips can guide revisions to prompts~\citep{long2026vista} or per-frame layouts~\citep{huang2026genmac}.
Our agent plans the frames of each motion and revises the GIF after checking each frame.

\section{GIFGen-Bench: A Benchmark for GIF Generation}
\label{sec:bench}

\bench evaluates GIF generation from three kinds of input: a text prompt, a still image to animate, and an existing GIF to edit.
It contains 205 cases in seven pools and defines 19 dimensions in four categories, each scored on the cases it applies to.
\Cref{sec:bench_dimensions} defines the dimensions and how each is scored, and \Cref{sec:bench_cases} describes the cases.

\begin{figure}[t]
\centering
\includegraphics[width=\textwidth]{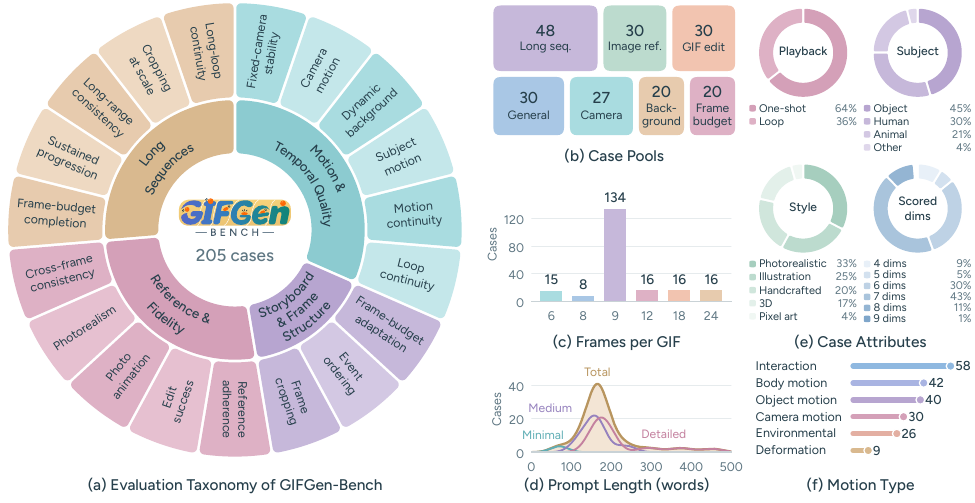}
\caption{Overview of \bench. (a) Evaluation taxonomy: four categories (inner ring) and their 19 dimensions (outer ring). (b)--(f) Statistics of the 205 cases: case pools, frames per GIF, prompt length by description tier, case attributes, and motion type.}
\label{fig:bench_composition}
\end{figure}

\subsection{Evaluation Dimensions}
\label{sec:bench_dimensions}

Drawing all frames as panels of one sprite sheet has failures of its own: the model may spread the action poorly over the panels, shift the camera or the subject between them, or leave panel borders that the cut carries into the frames.
To cover these failures and the requirements in \Cref{sec:intro}, we group the dimensions into four categories: motion control and temporal quality (M), storyboard and frame structure (S), reference adherence and fidelity (R), and long sequences (H).
\Cref{fig:bench_composition}(a) shows this taxonomy, and \Cref{tab:bench_dimensions} lists all 19 dimensions with the number of cases each applies to.

Unless noted otherwise, a dimension is scored by a VLM judge\footnote{We use \texttt{gpt-6.2-astra} with \texttt{xhigh} reasoning effort.} against criteria written for each case.
Each criterion describes what full, partial, and unmet fulfillment look like in that case, and the judge assigns credit 1, 0.5, or 0 and cites the frames that support its rating.
A case score is 100 times the mean credit of its criteria (\Cref{app:scoring}), and a model's score on a dimension is the mean over the cases the dimension applies to.
Every GIF is judged three times, and each case score is the mean of the three runs.
The judge receives the prompt, the decoded frames in playback order, and their display times, and a single request covers every dimension that applies to the GIF (\Cref{app:judge}).
On 400 GIFs from ten systems, these scores agree with human ratings with a mean Spearman's $\rho$ of 0.93 across dimensions (\Cref{app:human_eval}).

\begin{table}[t]
\centering
\small
\caption{The 19 dimensions of \bench. ``VLM'' denotes the judge with case-specific criteria, and Cases is the number of cases a dimension applies to. H2--H5 report existing dimensions on the long-sequence cases. $^\dagger$Only outputs cut from a sprite sheet receive S3.}
\label{tab:bench_dimensions}
\begin{tabular}{lllr}
\toprule
ID & Dimension & Scored by & Cases \\
\midrule
\multicolumn{4}{l}{\dimtag{Mcat}{\textit{Motion control and temporal quality}}} \\
\dimid{M1} & Fixed-camera stability & Landmark tracking & 161 \\
\dimid{M2} & Requested camera motion & VLM & 30 \\
\dimid{M3} & Dynamic background control & VLM & 20 \\
\dimid{M4} & Subject and local motion control & VLM & 155 \\
\dimid{M5} & Motion continuity & VLM (80\%) + frame interpolation (20\%) & 205 \\
\dimid{M6} & Loop continuity & VLM (80\%) + frame difference + optical flow & 73 \\
\midrule
\multicolumn{4}{l}{\dimtag{Scat}{\textit{Storyboard and frame structure}}} \\
\dimid{S1} & Frame-budget adaptation & VLM + frame count & 20 \\
\dimid{S2} & Event completeness and ordering & VLM + order matching & 46 \\
\dimid{S3} & Frame cropping quality & VLM with sheet and crop boxes & 205$^\dagger$ \\
\midrule
\multicolumn{4}{l}{\dimtag{Rcat}{\textit{Reference adherence and fidelity}}} \\
\dimid{R1} & Reference adherence & VLM with input & 60 \\
\dimid{R2} & Edit success & VLM with input & 30 \\
\dimid{R3} & Animation from photographs & R1, R4, R5 & 15 \\
\dimid{R4} & Photorealistic fidelity & VLM & 67 \\
\dimid{R5} & Cross-frame consistency & VLM & 205 \\
\midrule
\multicolumn{4}{l}{\dimtag{Hcat}{\textit{Long sequences}}} \\
\dimid{H1} & Frame-budget completion & VLM per frame slot & 48 \\
\dimid{H2} & Sustained action progression & M5 & 48 \\
\dimid{H3} & Long-range consistency & R5 & 48 \\
\dimid{H4} & Frame cropping at scale & S3 & 48 \\
\dimid{H5} & Long-sequence loop continuity & M6 & 24 \\
\bottomrule
\end{tabular}
\end{table}

\dimcategory{M}{Motion Control and Temporal Quality}
This category asks whether the GIF moves as requested and whether its motion reads as one continuous action.

\dimitem{M1}{Fixed-camera stability}
When the prompt fixes the camera, does the view stay still?
The judge marks up to five regions of static scenery, and we track corner features in these regions from each frame to the first with pyramidal Lucas--Kanade flow~\citep{lucas1981iterative}, fitting a similarity transform per frame.
We measure how far these transforms move a $5\times5$ grid of image points, in percent of the image diagonal.
The score falls linearly to zero as the 95th percentile of the frame-to-frame displacements reaches 1\% or the largest displacement from the first frame reaches 2\%.

\dimitem{M2}{Requested camera motion}
When the prompt asks for a pan, zoom, orbit, or other camera move, does the view change accordingly?
Each case has two or three criteria covering the direction, path, and final framing of the move.

\dimitem{M3}{Dynamic background control}
Do the requested background elements move while the camera and foreground stay still?
The judge grades the background motion and its spatial confinement separately, and the case score is 100 times the product of the two credits.

\dimitem{M4}{Subject and local motion control}
Do the named subjects, body parts, or objects perform the requested movements?
The criteria follow the actions in the prompt, including actions that an edit must preserve.

\dimitem{M5}{Motion continuity}
Do adjacent frames continue the motion without unexplained jumps, reversals, or resets?
The judge gives a verdict for every transition between adjacent frames, treating requested holds and reversals as continuous, and the share of passing transitions gives 80\% of the score.
The remaining 20\% comes from frame interpolation.
BiM-VFI~\citep{seo2025bimvfi} predicts each interior frame from its two neighbors at their display times, and its error inside the motion region marked by the judge is mapped to 0--100 using clean and corrupted control sequences (\Cref{app:calibration}).

\dimitem{M6}{Loop continuity}
For a looping GIF, does the motion carry across the jump from the last frame to the first?
The judge rates this junction against a case criterion, which gives 80\% of the score.
Two signals give 10\% each: the change in frame difference per millisecond at the junction relative to the neighboring transitions, and the change in DIS optical-flow~\citep{kroeger2016dis} velocity at the frames on either side of the junction.
Both signals are calibrated on clean loops and on loops with a repeated or skipped frame (\Cref{app:calibration}).

\dimcategory{S}{Storyboard and Frame Structure}
This category asks whether the system turns a request into the right frames: the requested events within the requested frame budget, delivered as cleanly extracted frames.

\dimitem{S1}{Frame-budget adaptation}
Can the system fit a described action into a set number of frames?
In expansion cases the prompt gives three keyframes and asks for nine frames, and the judge grades the two transitions between consecutive keyframes.
In compression cases the prompt describes more states than the six frames available, and the judge grades whether compatible states share frames while causally distinct states stay apart.
A GIF with the wrong number of frames scores 0.

\dimitem{S2}{Event completeness and ordering}
Are all required events present and in the right order?
Each case lists its visible events and the ordering constraints between them.
The judge names the frames in which each event appears, and we find the largest set of events whose frames satisfy the constraints, allowing any starting phase for a loop.
The score is the share of events in this set.

\dimitem{S3}{Frame cropping quality}
Are the frames cut cleanly from the sprite sheet?
The judge compares every delivered frame with its panel on the generated sheet and with the crop box used, and labels each frame as clean or as having a minor or major extraction defect, such as an edge of the neighboring panel or a cut through the subject.
Frames earn 1, 0.5, or 0, weighted by display time, and defects already present on the sheet are not counted.
Because the crop boxes follow the requested grid, this dimension also captures aspect-ratio errors: a panel drawn with a different aspect ratio from its grid cell yields a crop that includes a gutter or neighboring content or cuts off the subject.
Systems that output a GIF directly have no sheet and receive no S3 score.

\dimcategory{R}{Reference Adherence and Fidelity}
This category asks whether the GIF keeps what should not change and makes the changes an edit requests: the supplied input, a believable physical appearance, and its own look from frame to frame.

\dimitem{R1}{Reference adherence}
Does the GIF keep the identity, appearance, and requested composition of the supplied image or GIF?
For GIF edits, it also checks that the source motion and timing are kept wherever the edit leaves them unchanged.
The judge additionally receives the input image or the decoded source frames.

\dimitem{R2}{Edit success}
Does the edit make the requested change on the intended target and frames?
R2 applies to the GIF-edit cases.

\dimitem{R3}{Animation from photographs}
Can a photograph be animated without losing its identity and photographic character?
We report R1, R4, and R5 on the fifteen cases whose input is a real photograph.

\dimitem{R4}{Photorealistic fidelity}
When the prompt asks for realistic imagery, are anatomy, object structure, materials, and lighting believable?
Each case has one criterion for physical structure and contact and one for materials under light.

\dimitem{R5}{Cross-frame consistency}
Do identity, structure, and style stay the same across frames, apart from requested changes?
For each rating, the judge must compare the same feature in at least two frames.

\dimcategory{H}{Long Sequences}
This category asks whether the qualities above hold as the frame count grows to 12, 18, and 24.
H1 adds a judgment of each requested frame, and H2--H5 report existing dimensions on the long-sequence cases.

\dimitem{H1}{Frame-budget completion}
Does every requested frame show its requested state?
Each case describes what every frame slot should show, and the judge rates each slot.
We map each slot to the decoded frame on screen at the slot's midpoint, so a GIF is judged by what it shows at each moment regardless of how its frames are encoded, and slots past the end of the first playback earn nothing.
The score is 100 times the mean slot credit.

\dimitem{H2}{Sustained action progression}
M5 on the long-sequence cases.

\dimitem{H3}{Long-range consistency}
R5 on the long-sequence cases, where the judge also compares frames far apart in time.

\dimitem{H4}{Frame cropping at scale}
S3 on the long-sequence cases.

\dimitem{H5}{Long-sequence loop continuity}
M6 on the twenty-four looping long-sequence cases.

\subsection{Case Collection}
\label{sec:bench_cases}

\bench contains a general pool of ordinary requests and six targeted pools, each of which exercises a capability that ordinary requests rarely reach.
Pools determine which prompts a system must answer, while the dimensions that apply to a case follow from its criteria, so each case is scored on four to nine dimensions, 6.5 on average.
Every prompt asks for a GIF, either directly or as an animation sprite sheet for a GIF, and states the number of frames, the display time of each frame, and whether playback loops.
Across pools, 73 cases loop and 132 play once, and 175 keep the camera fixed.
\Cref{fig:bench_composition}(b)--(f) summarize the cases: pool sizes, frames per GIF, prompt length, playback, subject, visual style, scored dimensions per case, and motion type.
We used \texttt{gpt-6-astra} to write the prompts and \texttt{gpt-6.2-astra} to write the criteria of each case, and reviewed every prompt and criterion in detail.

\poolitem{General}
Thirty distinct scenarios cover facial expressions, gestures, animal actions, object motion, interactions between a subject and an object, and environmental motion.
Ten prompts are minimal, ten moderately detailed, and ten detailed; they request 6, 8, or 9 frames, and half of them loop.

\poolitem{Camera motion (M2)}
Nine scenes appear at three levels of camera complexity: a rotation or zoom from a stationary camera, a single camera path with parallax, and combined or two-stage moves.
Objects stay fixed in the scene, so any change of view must come from the camera.
All twenty-seven cases request nine frames and play once.

\poolitem{Dynamic background (M3)}
Twenty looping scenes keep the camera and the foreground subject still while part of the background moves.
Ten confine the motion to one element, such as a pendulum clock, and ten move a broad region, such as sea waves.
The nine frames sample one cycle of the motion.

\poolitem{Frame budget (S1, S2)}
Ten expansion cases describe three keyframes and ask for nine frames that open on the first keyframe and end on the third, leaving the position of the middle keyframe and the poses in between to the system.
Ten compression cases describe a short action with more states than the six frames available, so compatible states must share frames while causally distinct states stay apart.
All twenty play once.

\poolitem{Image reference (R1, R3)}
Thirty still images are animated: fifteen illustrations or renderings generated with Codex ImageGen and fifteen photographs, five from Pexels and ten from the sample data of scikit-image and the Open Access collection of The Metropolitan Museum of Art.
Fifteen cases use the image as the first frame, and fifteen use it as a content reference for a new scene.
All thirty request nine 4:3 frames, and seven of them loop.

\poolitem{GIF edit (R1, R2)}
Thirty nine-frame source GIFs, animated from the still images above with Codex ImageGen, are edited, and seven of the edited GIFs loop.
Ten edits add a caption, ten change appearance (such as color, pattern, or material), and ten change the motion.
Systems that do not accept GIF input receive the source frames as a single image in playback order.

\poolitem{Long sequence (H1--H5)}
Sixteen scene families appear at 12, 18, and 24 frames.
In eight content-expansion families, the prompt describes the state of every frame at 200\,ms per frame, and each longer version appends a six-frame action to the shorter one.
In eight temporal-sampling families, the same motion spans a fixed 3.6\,s at 300, 200, and 150\,ms per frame, and the system chooses the intermediate poses.
Four families in each setting loop.

\section{GIFGen: Agentic GIF Generation with Image Models}
\label{sec:agent}

\begin{figure}[t]
\centering
\includegraphics[width=\textwidth]{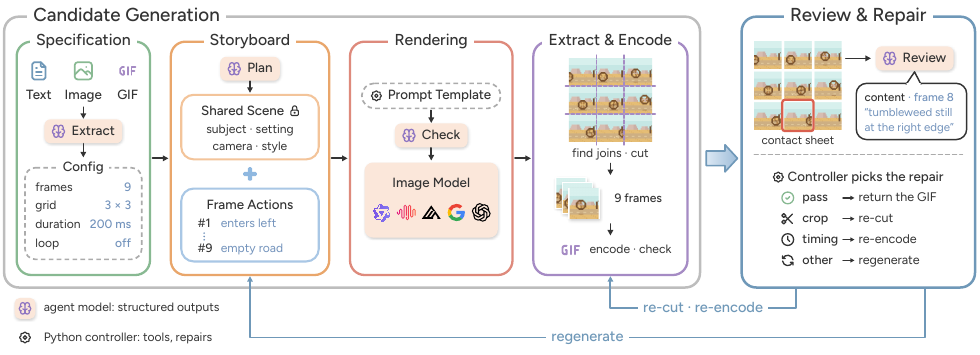}
\caption{Overview of \method on a nine-frame tumbleweed request. The review flags frame 8, and the controller regenerates the sheet with revised frame actions.}
\label{fig:agent_workflow}
\end{figure}

\method turns an image model into a GIF generator without modifying the model.
The image model draws all frames as cells of one sprite sheet, and \method cuts the sheet into frames and encodes them as a GIF.
Two components share the work.
An agent model, a multimodal language model\footnote{We use \texttt{Qwen3.8-27B} with the settings in \Cref{app:model_config}.}, produces only structured outputs: the specification of the request, a storyboard, and the issues found in each review.
A Python controller compiles these outputs into prompts, runs the image model and the processing tools, and chooses every repair (\Cref{fig:agent_workflow}).
\Cref{sec:agent_pipeline} follows a request from its specification to a GIF, and \Cref{sec:agent_repair} describes how each candidate is reviewed and repaired.

\subsection{Pipeline}
\label{sec:agent_pipeline}

\paragraph{Specification.}
The frame count, display times, and loop mode determine how the motion must be planned, so they are settled first.
The agent model extracts what the user states: the subject and its ordered actions, the number of frames $F$ or a grid of $R\times C$ cells, the canvas size, the display time of each frame, whether playback loops, and any further constraints.
It asks the user only when the frame budget is undetermined or requirements conflict.
The controller completes the specification so that $F\le RC$: given only $F$, it chooses about $\sqrt{F}$ rows and enough columns for all frames, and it fills the remaining values with defaults.
An input image or GIF is attached to every call of the agent model and, if the image model accepts image input, to every rendering request.
A GIF is supplied as one image of its frames in playback order.

\paragraph{Storyboard.}
Asked for an animation in a single prompt, an image model may spread the action poorly over the cells or shift the subject and camera between them (\Cref{sec:bench_dimensions}).
The agent model therefore writes a storyboard that separates what stays fixed from what changes.
One description covers the shared scene: subject identity, setting, camera, lighting, style, props, and invariants.
A list of $F$ actions then gives one visible instant per frame.
The agent model adds intermediate states when the request has fewer beats than frames and merges compatible states when it has more, without dropping required events.
For a loop, the frames complete the return motion, and a separate note describes how the last frame leads into the first.
The controller places the actions in the first $F$ cells in row-major order.

\paragraph{Rendering.}
The controller fills a fixed template with the storyboard: the grid and canvas size, the cell boundaries as fractions of the canvas, the shared scene, the action of each cell, the loop note or the required ending, and the user constraints.
The template asks for equal cells tiled edge to edge without borders, gutters, or labels, and any trailing cells repeat the last pose.
Before rendering, the agent model checks the compiled prompt against the specification and the storyboard, and one storyboard revision may address the issues it finds.
If the image model comes with a prompt enhancer, the checked prompt passes through it and the enhanced prompt is used verbatim.
The image model then renders one sheet.

\paragraph{Extraction and encoding.}
A rendered sheet does not always match its grid: cells can be drawn slightly off the nominal lines or separated by gutters that a uniform cut carries into the frames.
The extractor therefore searches for the join between adjacent cells near each nominal grid line.
If every join lies on its nominal line and no solid gutter is found, the sheet is cut into equal cells.
Otherwise each cell is cut at the detected joins, and joins with weak evidence stay on their nominal lines.
The first $F$ cells are brought to a common size and encoded with one shared 256-color palette, and any trailing cells are discarded.
The controller decodes the GIF and checks its frame count, frame order, frame size, display times, and loop setting against the specification.

\subsection{Review and Bounded Repair}
\label{sec:agent_repair}

The controller's checks confirm the structure of a GIF but not whether its frames show the requested motion.
The agent model therefore reviews every candidate from a contact sheet and from each frame in playback order, against the specification and the storyboard.
It either accepts the candidate or reports up to eight issues, each labeled as grid, crop, content, motion, loop, or timing and tied to frame indices and visible evidence.
Because a cropping or timing error does not require a new image, the controller selects the repair from these labels.
First, if every issue concerns cropping, the controller cuts the same sheet again with a 2-pixel larger inset, at most twice per sheet.
Second, if every issue concerns timing, it re-encodes the frames once with the display time suggested by the review, unless the user specified the display time.
Finally, any other issue calls for a new sheet.
The agent model revises the frame actions with the shared scene unchanged, and a changed storyboard passes through the rendering stage again; an unchanged one is rendered again with a new seed.
An exhausted budget ends the task.
Each task renders at most two sheets, and \method returns the accepted GIF, or the latest candidate if none is accepted.

\section{Experiments}

\subsection{Experimental Setup}
\label{sec:exp_setup}

We evaluate 16 image models, 11 proprietary and 5 open-weight, and run ten of them with \method as well.
The proprietary models are GPT Image 2.6~\citep{openai2026images26} and 2.5~\citep{openai2026images25}, each in its Sunburst and Flare versions, GPT Image 2.6 called through the built-in image generation tool of Codex, Nano Banana 2.1~\citep{google2026nanobanana21}, 2~\citep{google2026nanobanana2}, 2 Lite~\citep{google2026nanobanana2lite}, and Pro~\citep{google2025nanobananapro}, Qwen Image 3.0 Pro~\citep{qwen2026image3}, and Seedream 5.0 Pro~\citep{bytedance2026seedream5pro}.
The open-weight models are Qwen Image 2.1~\citep{qwen2026image21}, MiniMax H3 Image~\citep{minimax2026h3image}, FLUX 3 Image Klein~\citep{bfl2026flux3klein}, MOSS Image SFT~\citep{mosi2026mossimage}, and Krea 2 Turbo~\citep{lee2026krea2}.

Used directly, a model draws all frames of a case on one sprite sheet, which we cut into equal cells and encode as a GIF.
GPT Image 2.6 Sunburst and Flare instead return a GIF, except in the 32 cases with 18 or 24 frames, where they also draw a sprite sheet.
Since their GIFs come without a sheet, these two models receive no S3 or H4 when used directly.
MOSS Image SFT and Krea 2 Turbo accept only text, so they are evaluated on the 145 text-only cases and receive no R1--R3.
Model configurations are listed in \Cref{app:model_config}.

\subsection{Main Results}
\label{sec:exp_results}

\Cref{tab:main_results} reports the scores of all models.
Avg.\ is the mean of the dimensions a model receives in a category.
Overall is the mean of all dimensions a model receives, without counting R3 and H2--H5 again because their cases are already scored under other dimensions.

\begin{table}[!t]
\centering
\scriptsize
\setlength{\tabcolsep}{1.05pt}
\renewcommand{\arraystretch}{1.22}
\caption{Results on \bench. Shaded columns add \method to the model on their left. Bold and underline mark the best and second best in each group.}
\label{tab:main_results}
\setlength{\aboverulesep}{0pt}\setlength{\belowrulesep}{0pt}  
\begin{tabular}{@{}c@{\hspace{3pt}}lNNGNGNGNGNGNNNNN|NGNGNGNGNG@{}}
\toprule
& & \multicolumn{16}{c|}{Proprietary} & \multicolumn{10}{c}{Open-weight} \\
\cmidrule(lr){3-18}\cmidrule(lr){19-28}
& & \rothead{GPT Image 2.6 (Codex)} & \rothead{GPT Image 2.6 Sunburst} & \rothead{+\,\method} & \rothead{GPT Image 2.6 Flare} & \rothead{+\,\method} & \rothead{GPT Image 2.5 Sunburst} & \rothead{+\,\method} & \rothead{GPT Image 2.5 Flare} & \rothead{+\,\method} & \rothead{Nano Banana 2.1} & \rothead{+\,\method} & \rothead{Nano Banana 2} & \rothead{Nano Banana 2 Lite} & \rothead{Nano Banana Pro} & \rothead{Qwen Image 3.0 Pro} & \rothead{Seedream 5.0 Pro} & \rothead{Qwen Image 2.1} & \rothead{+\,\method} & \rothead{MiniMax H3 Image} & \rothead{+\,\method} & \rothead{FLUX 3 Image Klein} & \rothead{+\,\method} & \rothead{MOSS Image SFT} & \rothead{+\,\method} & \rothead{Krea 2 Turbo} & \rothead{+\,\method} \\
& & \modellogo{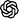} & \modellogo{openai} & & \modellogo{openai} & & \modellogo{openai} & & \modellogo{openai} & & \modellogo{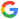} & & \modellogo{google} & \modellogo{google} & \modellogo{google} & \modellogo{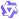} & \modellogo{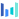} & \modellogo{qwen} & & \modellogo{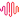} & & \modellogo{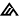} & & \modellogo{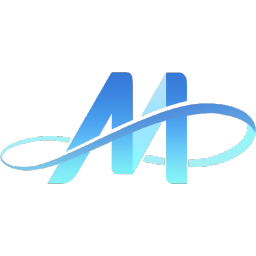} & & \modellogo{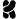} & \\
\midrule
\multirow{7}{*}{\rotatebox[origin=c]{90}{Motion}} & \dimid{M1} & \second{74.9} & \best{81.2} & 60.8 & 62.8 & 61.7 & 60.3 & 68.5 & 55.7 & 54.5 & 25.0 & 25.4 & 20.1 & 9.1 & 30.7 & 17.4 & 16.0 & 8.7 & 14.3 & \second{38.8} & \best{46.3} & 8.4 & 11.4 & 20.2 & 24.3 & 5.7 & 9.2 \\
 & \dimid{M2} & \second{66.9} & 61.6 & \best{73.9} & 47.4 & 60.6 & 50.4 & 60.4 & 47.1 & 55.4 & 55.6 & 58.2 & 48.8 & 41.9 & 49.1 & 48.8 & 52.8 & 38.6 & \second{39.3} & 17.1 & \best{49.1} & 27.3 & 31.6 & 19.8 & 23.7 & 16.4 & 16.5 \\
 & \dimid{M3} & 70.0 & \second{78.8} & \best{79.6} & 52.9 & 62.1 & 53.3 & 77.1 & 48.8 & 51.3 & 33.3 & 41.3 & 25.4 & 20.4 & 32.1 & 29.6 & 29.2 & 15.4 & \second{28.3} & 12.5 & \best{53.8} & 17.9 & 24.2 & 8.8 & 23.8 & 5.8 & 14.2 \\
 & \dimid{M4} & \second{84.4} & 80.0 & \best{85.9} & 73.6 & 79.1 & 77.7 & 82.1 & 74.7 & 78.5 & 72.4 & 73.1 & 68.7 & 61.5 & 68.2 & 67.0 & 67.7 & 50.1 & \second{61.1} & 50.2 & \best{74.2} & 48.2 & 53.4 & 43.2 & 54.6 & 20.0 & 24.8 \\
 & \dimid{M5} & \second{94.4} & 94.0 & \best{94.5} & 87.2 & 87.8 & 84.2 & 89.4 & 78.3 & 78.5 & 73.2 & 75.7 & 65.9 & 53.8 & 72.3 & 64.0 & 68.0 & 40.7 & 51.2 & 54.0 & \best{76.9} & 49.2 & \second{55.1} & 44.3 & 54.7 & 34.9 & 43.7 \\
 & \dimid{M6} & 65.8 & 68.9 & \best{78.9} & 60.6 & 62.1 & 57.4 & \second{73.3} & 53.9 & 62.4 & 43.3 & 52.3 & 36.3 & 27.1 & 40.8 & 41.9 & 38.8 & 23.1 & 36.3 & 23.7 & \best{57.2} & 26.7 & \second{41.2} & 13.0 & 34.9 & 12.0 & 16.5 \\
 & \bfseries Avg. & 76.1 & \second{77.4} & \best{78.9} & 64.1 & 68.9 & 63.9 & 75.1 & 59.7 & 63.4 & 50.5 & 54.3 & 44.2 & 35.6 & 48.9 & 44.8 & 45.4 & 29.4 & \second{38.4} & 32.7 & \best{59.6} & 29.6 & 36.1 & 24.9 & 36.0 & 15.8 & 20.8 \\
\midrule
\multirow{4}{*}{\rotatebox[origin=c]{90}{Storyboard}} & \dimid{S1} & \second{90.4} & 79.2 & \best{92.5} & 72.9 & \second{90.4} & 82.5 & 87.1 & 65.4 & 81.7 & 75.8 & 84.2 & 64.2 & 61.3 & 68.3 & 70.0 & 78.8 & 47.1 & \second{64.6} & 34.6 & \best{68.3} & 38.8 & 53.8 & 46.3 & 63.3 & 32.1 & 32.5 \\
 & \dimid{S2} & \best{97.1} & 91.1 & \second{96.1} & 80.8 & 93.7 & 91.7 & 93.7 & 87.8 & 90.1 & 86.1 & 90.4 & 82.6 & 76.7 & 81.7 & 79.3 & 85.1 & 61.4 & 74.9 & 55.7 & \best{82.9} & 52.8 & 67.5 & 57.9 & \second{79.5} & 34.9 & 41.1 \\
 & \dimid{S3} & 82.1 & -- & \second{92.8} & -- & 85.3 & 81.0 & \best{93.8} & 78.9 & 89.3 & 59.5 & 84.7 & 54.3 & 52.2 & 60.2 & 51.0 & 59.3 & 59.6 & \second{81.7} & 64.2 & \best{85.3} & 45.2 & 68.5 & 46.3 & 57.6 & 33.1 & 67.7 \\
 & \bfseries Avg. & 89.9 & 85.1 & \best{93.8} & 76.9 & 89.8 & 85.1 & \second{91.5} & 77.4 & 87.0 & 73.8 & 86.4 & 67.0 & 63.4 & 70.1 & 66.8 & 74.4 & 56.0 & \second{73.7} & 51.5 & \best{78.8} & 45.6 & 63.3 & 50.2 & 66.8 & 33.4 & 47.1 \\
\midrule
\multirow{6}{*}{\rotatebox[origin=c]{90}{Reference}} & \dimid{R1} & \best{97.1} & 86.7 & 88.0 & 82.3 & 83.5 & 90.7 & 82.0 & 88.8 & 84.5 & \second{91.3} & 83.7 & 88.8 & 84.8 & 87.9 & 86.6 & 81.9 & 48.3 & 66.7 & \best{86.4} & \second{85.9} & 80.9 & 81.9 & -- & -- & -- & -- \\
 & \dimid{R2} & 88.1 & \best{91.9} & 87.9 & 82.2 & 87.4 & 83.6 & \second{90.9} & 80.0 & 80.5 & 76.7 & 73.9 & 71.0 & 62.8 & 72.8 & 65.8 & 71.9 & 51.4 & \second{70.3} & 62.3 & \best{77.0} & 61.4 & 52.9 & -- & -- & -- & -- \\
 & \dimid{R3} & 93.8 & \best{95.1} & \second{94.4} & 93.8 & 93.9 & 92.2 & 93.5 & 90.0 & 93.4 & 88.7 & 88.2 & 85.5 & 83.8 & 85.2 & 85.2 & 83.5 & 62.6 & 68.4 & 83.8 & \best{87.7} & \second{84.2} & 83.4 & -- & -- & -- & -- \\
 & \dimid{R4} & 94.8 & \best{97.4} & 95.6 & 94.7 & 92.2 & 90.7 & 91.0 & 91.0 & 91.2 & \second{95.8} & 95.3 & 94.4 & 92.7 & 94.7 & 80.8 & 81.6 & 83.2 & 85.6 & 85.9 & \best{88.2} & 86.9 & \second{87.1} & 75.7 & 82.9 & 80.0 & 83.3 \\
 & \dimid{R5} & \second{95.7} & 95.2 & \best{96.6} & 92.0 & 91.9 & 91.4 & 93.7 & 89.2 & 90.1 & 87.2 & 90.2 & 84.0 & 77.2 & 87.5 & 77.0 & 86.0 & 67.3 & 71.0 & 89.8 & \best{92.0} & 77.8 & 78.8 & 73.4 & 85.5 & \second{91.0} & 90.1 \\
 & \bfseries Avg. & \best{93.9} & \second{93.3} & 92.5 & 89.0 & 89.8 & 89.7 & 90.2 & 87.8 & 87.9 & 87.9 & 86.3 & 84.8 & 80.2 & 85.6 & 79.1 & 81.0 & 62.6 & 72.4 & 81.6 & \second{86.1} & 78.2 & 76.8 & 74.5 & 84.2 & 85.5 & \best{86.7} \\
\midrule
\multirow{6}{*}{\rotatebox[origin=c]{90}{Long seq.}} & \dimid{H1} & 81.2 & 80.6 & \best{85.7} & 66.9 & 73.3 & 68.1 & \second{81.5} & 61.5 & 69.8 & 58.1 & 63.5 & 46.3 & 36.2 & 55.7 & 49.7 & 53.1 & 34.2 & \second{40.1} & 35.7 & \best{63.6} & 26.1 & 32.3 & 26.9 & 36.2 & 11.2 & 13.0 \\
 & \dimid{H2} & \second{79.7} & 77.4 & \best{83.1} & 64.6 & 71.6 & 66.8 & 76.6 & 59.4 & 66.1 & 57.4 & 61.2 & 48.9 & 36.9 & 56.9 & 48.9 & 54.8 & 39.0 & \second{45.2} & 43.0 & \best{63.9} & 33.4 & 39.1 & 35.7 & 38.3 & 16.7 & 19.1 \\
 & \dimid{H3} & 91.5 & \second{92.5} & \best{93.1} & 85.9 & 86.5 & 80.2 & 87.5 & 78.0 & 81.4 & 82.6 & 80.5 & 81.3 & 66.3 & 78.8 & 63.2 & 76.7 & 57.5 & 58.2 & 79.9 & 85.2 & 66.0 & 65.8 & 62.8 & 76.6 & \best{89.2} & \second{85.4} \\
 & \dimid{H4} & 79.5 & -- & \best{90.4} & -- & 64.1 & 70.8 & \second{87.9} & 65.4 & 76.6 & 40.7 & 73.8 & 37.3 & 28.0 & 51.4 & 44.8 & 54.0 & 46.0 & \second{72.1} & 50.2 & \best{85.4} & 40.1 & 69.2 & 48.4 & 50.3 & 24.6 & 53.9 \\
 & \dimid{H5} & 51.7 & 56.4 & \best{66.2} & 39.1 & 51.6 & 44.8 & \second{57.2} & 35.2 & 51.1 & 20.9 & 44.6 & 19.9 & 20.2 & 27.6 & 25.5 & 28.4 & 20.4 & \second{26.1} & 18.2 & \best{48.6} & 18.1 & 24.3 & 13.6 & 22.5 & 9.4 & 15.1 \\
 & \bfseries Avg. & 76.7 & 76.7 & \best{83.7} & 64.1 & 69.4 & 66.2 & \second{78.2} & 59.9 & 69.0 & 52.0 & 64.7 & 46.7 & 37.5 & 54.1 & 46.4 & 53.4 & 39.4 & \second{48.3} & 45.4 & \best{69.3} & 36.7 & 46.1 & 37.5 & 44.8 & 30.2 & 37.3 \\
\midrule
\multicolumn{2}{@{}l}{\bfseries Overall} & \second{84.5} & 83.6 & \best{86.3} & 73.6 & 79.4 & 75.9 & 83.2 & 71.5 & 75.5 & 66.7 & 70.8 & 60.8 & 54.1 & 64.4 & 59.2 & 62.2 & 44.9 & \second{56.1} & 50.8 & \best{71.5} & 46.3 & 52.8 & 39.6 & 51.8 & 31.4 & 37.7 \\
\bottomrule
\end{tabular}
\end{table}

\paragraph{Capabilities are uneven across dimensions.}
Nine of the 11 proprietary models score above 80 on cross-frame consistency (R5).
On loop continuity (M6), however, eight score below 60 and the best reaches only 68.9.
Fixed-camera stability (M1) varies the most, from 9.1 to 81.2.

\paragraph{Good frames do not ensure controlled motion.}
Nano Banana 2.1 and Nano Banana Pro score 95.8 and 94.7 on photorealistic fidelity (R4), but 25.0 and 30.7 on M1.
Nano Banana 2 Lite even scores slightly higher than GPT Image 2.5 Sunburst on R4, 92.7 against 90.7, but only 9.1 against 60.3 on M1.

\paragraph{Long sequences hurt motion more than consistency.}
From all cases to the long-sequence cases, the average of the proprietary models falls from 75.9 to 59.2 on motion continuity (M5 and H2) and from 48.6 to 33.6 on loop continuity (M6 and H5).
Both scores fall for every one of these models.
Cross-frame consistency falls less, from 87.5 to 79.7 (R5 and H3).

\paragraph{Open-weight models lag most in planning and motion.}
On average, the open-weight models score 33.8 points below the proprietary ones on frame-budget adaptation (S1) and 28.9 points below on loop continuity (M6).
The gap is only 9.3 points on photorealistic fidelity (R4) and 7.7 points on cross-frame consistency (R5).

\paragraph{\method improves motion and planning the most.}
\method raises the Overall score of all ten models, by 8.1 points on average.
All ten gain on requested camera motion (M2), event completeness and ordering (S2), and frame-budget completion (H1).
The largest average gains are on frame cropping quality (S3, 20.1), frame-budget adaptation (S1, 14.4), and loop continuity (M6, 13.3).
Fixed-camera stability (M1), reference adherence (R1), photorealistic fidelity (R4), and cross-frame consistency (R5) gain less than 3 points on average, and some models lose points on them.
The open-weight models gain 11.4 points on average, more than twice the 4.8 points of the proprietary ones.

\subsection{Ablation Study}
\label{sec:ablation}

We evaluate five configurations of Qwen Image 2.1 (see \Cref{app:agent_stats} for additional models) on all 205 cases.
For blind selection (C), \texttt{Qwen3.8-27B} chooses between two GIFs generated from the same prompt with different seeds.
We estimate conditional 95\% confidence intervals for differences in Overall using 10{,}000 paired bootstrap samples stratified by case pool.

\begin{table}[!ht]
\centering
\footnotesize
\setlength{\tabcolsep}{3pt}
\caption{Ablation on Qwen Image 2.1. Groups B--E use adaptive cropping.}
\label{tab:ablation}
\begin{tabular*}{\textwidth}{@{\extracolsep{\fill}}clccccccc@{}}
\toprule
Group & Configuration & Sheets/case & Motion & Storyboard & Reference & Long seq. & S3 & Overall \\
\midrule
A & Direct, uniform cropping & 1.00 & 29.21 & 52.75 & 62.93 & 40.17 & 58.99 & 44.20 \\
B & Direct, adaptive cropping & 1.00 & 29.15 & 59.59 & 63.10 & 43.86 & 79.80 & 45.65 \\
C & Direct, blind selection & 2.00 & 29.44 & 62.80 & 63.29 & 45.94 & 81.81 & 46.63 \\
\midrule
D & \method, first candidate & 1.00 & 35.24 & 71.58 & 71.40 & \best{49.55} & \best{83.18} & 53.89 \\
E & \method, full workflow & 1.92 & \best{39.07} & \best{72.51} & \best{73.75} & 49.28 & 82.75 & \best{56.47} \\
\midrule
\end{tabular*}\par\nointerlineskip
\begin{tabular*}{\textwidth}{@{\extracolsep{\fill}}lccccccc@{}}
Comparison & $\mathrm{B}-\mathrm{A}$ & $\mathrm{C}-\mathrm{B}$ & $\mathrm{D}-\mathrm{B}$ & $\mathrm{D}-\mathrm{C}$ & $\mathrm{E}-\mathrm{C}$ & $\mathrm{E}-\mathrm{D}$ & $\mathrm{E}-\mathrm{A}$ \\
\midrule
Overall gain & $+1.45$ & $+0.98$ & $+8.24$ & $+7.26$ & $+9.84$ & $+2.58$ & $+12.27$ \\
95\% CI & $[0.77, 2.16]$ & $[0.01, 2.02]$ & $[5.88, 10.62]$ & $[4.82, 9.74]$ & $[7.42, 12.30]$ & $[0.66, 4.64]$ & $[10.02, 14.58]$ \\
\bottomrule
\end{tabular*}
\end{table}

\paragraph{Most of the gain appears in the first \method candidate.}
The full workflow (E) raises Overall by 12.27 points over direct generation with uniform cropping (A).
Adaptive cropping on the same sheets (A~to~B) contributes 1.45 points.
S3 rises by 20.81 points, while the mean of the other 13 dimensions in Overall falls by 0.04.
Planning and prompt preparation (B~to~D) add 8.24 points.
With one render, \method (D) outscores blind selection from two direct samples (C) by 7.26 points.
Review, repair, and regeneration (D~to~E) add a further 2.58 points, with the largest gain in motion.
Hence, one render suffices when latency matters, while a second can trade extra test-time compute for~higher~quality.

\FloatBarrier
\section{Conclusion and Limitations}

We introduced \bench, a benchmark for GIF generation with image models.
Our evaluation of 16 models shows that drawing good frames and turning them into the requested motion are different abilities, and that current models are stronger at the first.
\method narrows this gap by planning, reviewing, and repairing each GIF around an unmodified image model, and it helps open-weight models most.
Its main limitation is that it does not train the image model, so what the model itself struggles to draw, such as a fixed camera, improves little.
Training image models to plan and hold a motion across frames is a natural next step toward animating on cue.

\bibliographystyle{unsrt}
\bibliography{references}

\clearpage
\beginappendix
\crefalias{section}{appendix}

\section{Extended Related Work}
\label{app:related_work}

\paragraph{Diffusion Models for Visual Generation.}
Diffusion models learn to reverse a gradual noising process, a view established by denoising diffusion and score-based formulations~\citep{ho2020ddpm,song2021score}.
Faster samplers~\citep{song2021ddim}, learned noise variances~\citep{nichol2021improved}, and classifier or classifier-free guidance~\citep{dhariwal2021diffusion,ho2022cfg} then made sampling cheaper and more faithful to the condition.
Latent diffusion denoises in a compressed latent space conditioned on pretrained text encoders, which made high-resolution text-to-image generation practical~\citep{rombach2022ldm,podell2024sdxl}.
Transformer backbones have since taken over from the U-Net~\citep{bao2023uvit,peebles2023dit,gao2023mdt,chen2024pixartsigma,xu2026crosslayer}.
These backbones are now commonly trained with flow matching~\citep{lipman2023flow} and process text and image tokens in joint attention~\citep{esser2024sd3,wu2025qwenimage,li2026templatetokens}.
The same backbones support instruction-based image editing~\citep{brooks2023instructpix2pix,labs2025kontext} and extend to video through temporal layers or spatiotemporal attention~\citep{ho2022video,blattmann2023svd,yang2025cogvideox,wan2025wanvideo}.
\method leaves these image models unchanged and turns them into GIF generators by planning each motion and checking every frame.

\section{Evaluation Details}
\label{app:eval}

\Cref{app:scoring} gives how each dimension computes a case score, \Cref{app:calibration} how the numeric signals of M5 and M6 are calibrated, and \Cref{app:judge} the prompts of the judge.

\subsection{Scoring}
\label{app:scoring}

Credits of 1, 0.5, and 0 stand for full, partial, and unmet.
A GIF has $N$ decoded frames, and $D$ is the length of its image diagonal in pixels.
The numeric signals of M5 and M6 map an error $e$ to a score through two anchors, $L$ for continuous motion and $H$ for broken motion:
\begin{equation}
q(e) = 100\cdot\min\!\Bigl(1,\max\!\Bigl(0,\frac{H-e}{H-L}\Bigr)\Bigr).
\end{equation}

\paragraph{Criteria.}
M2, M4, R1, R2, R4, and R5 score 100 times the mean credit of their criteria, and M3 scores 100 times the product of the credits of its two criteria.
R3 reports R1, R4, and R5 on the fifteen cases with a photograph as input, and H2--H5 report M5, R5, S3, and M6 on the long-sequence cases.

\paragraph{M1.}
In each region that the judge marks in frame 1, up to 25 Shi--Tomasi corners~\citep{shi1994good} are tracked to every later frame with pyramidal Lucas--Kanade flow~\citep{lucas1981iterative}.
A corner is kept if tracking it back to frame 1 ends within $\max(1, 0.002D)$ pixels of its start.
A similarity transform fitted to the kept corners with RANSAC registers the frame to frame 1 if at least six corners and 60\% of them are inliers and the inliers lie in two regions at least $0.15D$ apart.
Otherwise, tracking is repeated with $9\times9$ and $15\times15$ windows, and the $9\times9$ fit is used if the two fits place the image corners within $0.0015D$ of each other.
A frame that still fails is registered by the median Farneb\"{a}ck flow~\citep{farneback2003two} over the most textured quarter of the pixels in each region.
Let $T_k$ map frame 1 to frame $k$, and let $d(T)$ be the root-mean-square displacement of a $5\times5$ grid of image points under $T$, in percent of $D$.
With $j$ the 95th percentile of $d(T_{k+1}T_k^{-1})$ over $k$ and $m=\max_k d(T_k)$,
\begin{equation}
\mathrm{M1} = 100\cdot\max\bigl(0,\,1-\max(j,\,m/2)\bigr).
\end{equation}
Fourteen of the 175 fixed-camera cases lack static scenery that can be tracked and are left out of M1.

\paragraph{M5.}
Let $c_i$ be the midpoint of the display interval of frame $i$.
BiM-VFI~\citep{seo2025bimvfi} predicts each interior frame $i$ from frames $i-1$ and $i+1$ at time $(c_i-c_{i-1})/(c_{i+1}-c_{i-1})$, and $e$ is the mean absolute RGB error of the predictions inside the motion region that the judge marks, averaged over the interior frames.
With $f$ of the $N-1$ transitions judged faulty,
\begin{equation}
\mathrm{M5} = 80\Bigl(1-\frac{f}{N-1}\Bigr) + 0.2\,q(e).
\end{equation}

\paragraph{M6.}
Both signals use the frames $N-1$, $N$, $1$, and $2$ around the loop junction.
Let $r_-$, $r_J$, and $r_+$ be the mean absolute RGB differences of the transitions $N-1\to N$, $N\to1$, and $1\to2$, each divided by the mean display time of its two frames.
The frame-difference error is
\begin{equation}
e_\mathrm{diff} = \left|\log\frac{r_J+10^{-3}}{(r_-+r_+)/2+10^{-3}}\right|.
\end{equation}
For the flow error, DIS optical flow runs on grayscale frames scaled to at most 256 pixels per side.
At frames $N$ and $1$, the flows to the previous and to the next frame are divided by the time between the frames, so that they cancel under constant velocity.
The norm of their sum is averaged over the 10\% of pixels with the strongest motion, and $e_\mathrm{flow}$ is the mean of this value at the two frames.
With credit $c$ on the junction criterion,
\begin{equation}
\mathrm{M6} = 80c + 0.1\,q(e_\mathrm{diff}) + 0.1\,q(e_\mathrm{flow}).
\end{equation}

\paragraph{S1.}
S1 scores 50 times the sum of the credits of its two criteria if the GIF has the requested number of frames, and 0 otherwise.

\paragraph{S2.}
Each event has an anchor, which requires it in the first frame, the last frame, an interior frame, or any frame, and it lists the events that must appear strictly before it or no later than it.
These order constraints also hold through events that are missing.
The judge reports every frame that shows each event.
S2 is 100 times the share of events in the largest set whose events can each be placed on one of their reported frames with all anchors and order constraints in the set satisfied.
To test a set, its events are placed in order, each on the earliest reported frame that its constraints allow.
For looping cases whose events may begin at any phase, every rotation of the frame order is tried.

\paragraph{S3.}
Each defect that the judge reports names its frames, the affected edges, its kind (clipped content, a framing shift, or contamination from outside the panel), and its severity, and a framing shift cites an adjacent frame for comparison.
A frame earns 1 without a defect, 0.5 if its most severe defect is minor, and 0 if it is major, and S3 is 100 times the mean of these credits weighted by display time.

\paragraph{H1.}
A case with $S$ slots of $\tau$\,ms maps slot $i$ to the frame on screen at time $(i-\tfrac12)\tau$, and a slot after the end of the GIF earns 0.
H1 is 100 times the mean slot credit.

\subsection{Calibration of M5 and M6}
\label{app:calibration}

The anchors $L$ and $H$ are median errors on clean and on corrupted synthetic sequences.
The sequences are rendered with NumPy and Pillow: a randomly textured block moves over a fixed, randomly textured background at $240\times160$ pixels.

\paragraph{M5.}
Ten scenes have nine frames of 200\,ms each, and a $46\times38$-pixel block follows one of three motions.
In four scenes it moves from left to right at constant speed, in three it moves right, slows, turns, and returns to its start, and in three it moves right, rests for three frames, and moves on.
Each scene has a clean version and a corrupted version that plays the frames in the order 1, 5, 2, 7, 3, 8, 4, 9, 5, with the same frame count and display times.
With $e$ measured inside the motion region, the clean and corrupted sequences give $L=10.83$ and $H=41.31$.

\paragraph{M6.}
Sixteen looping scenes calibrate the two signals, four for each motion: an elliptical orbit, a horizontal slide back and forth, a turn at the junction, and a hold at the junction.
Eight loops have 16 frames of 100\,ms, four have 20 frames of 150\,ms, and four have 24 frames of 200\,ms.
Each clean loop has two corrupted versions with the same display times: one appends frame 1 after frame $N$, which repeats a frame at the junction, and one drops frame $N$, which skips a frame.
The clean and repeated loops give the anchors of $e_\mathrm{diff}$, $L=0.126$ and $H=2.709$, and the clean and skipped loops give those of $e_\mathrm{flow}$, $L=23.77$ and $H=68.31$.

\subsection{Judge Prompts}
\label{app:judge}

In each run, the judge receives one request per GIF, which covers every dimension that applies to its case.
The request attaches the decoded frames in playback order and, for S3, the generated sprite sheet.
For the image-reference and GIF-edit cases, it also attaches the input image or the decoded frames of the input GIF, numbered separately from the output frames.
Its text follows the template below and holds one block for each dimension: the instructions shared by all cases of the dimension, the criteria of the case in JSON, and for some dimensions further instructions computed from the GIF.
A JSON schema sent with the request fixes the format of the judgments.

\begin{promptbox}{Request template}
\begin{PromptText}
Evaluate the GIF for {case_id}. Attachments 1 through {N} are the decoded frames in playback order. Attachment {N+1} is the generated sprite sheet, used only for S3 attribution. Display durations in ms in the same order: {durations_ms}. Return a separate judgment under each requested dimension key. Apply that dimension's own anchors and cite original frame indices. Use only these images and the original request. Do not call tools.

Original request:
{original_generation_or_editing_prompt}

{reference_input_description_if_applicable}

{dimension_id} — {dimension_name}

{dimension_instructions}

{case_specific_rubric_json}

{output_specific_instructions_if_applicable}
\end{PromptText}
\end{promptbox}

The last four lines repeat for each dimension that applies.
For a GIF without a sprite sheet, the request omits the sheet, the crop boxes, and the S3 block.

\paragraph{Instructions computed from the output.}
M5 states the number of transitions between adjacent frames, one fewer than the decoded frames, and the format of the motion region.
M6 names the frames around the loop junction and the transition from the last frame to the first.
On the long-sequence cases, R5 also asks for comparisons between frames far apart in time.
H1 gives the decoded frame on screen at the midpoint of each requested time slot.
S3 gives the size and grid of the sheet and the crop boxes used.

\paragraph{Shared instructions.}
The boxes below give the instructions shared by all cases of each dimension.

\begin{promptbox}{\dimid{M1} Fixed-camera stability}
\begin{PromptText}
Select one to five compact regions in frame 1 for measuring fixed-camera motion. Prefer textured scene features that should stay fixed in the world and remain visible throughout the sequence. Spread the regions across the image when possible. Use the strongest available background patches when texture is faint. Favor scene geometry over moving subjects, shadows, lettering or image borders. Give each region a short English name and a box [left, top, right, bottom] in 0–1000 coordinates relative to frame 1, with the origin at the top left. Return the case id and the regions.
\end{PromptText}
\end{promptbox}

\begin{promptbox}{\dimid{M2} Requested camera motion}
\begin{PromptText}
Judge the requested camera motion using the ordered frames at their supplied display times and this case's rubric. For each question, first describe the visible change, then assign exactly one rating: full, partial or unmet. Return one object per criterion with its criterion ID, rating, evidence_frames (one-based indices), and a short observation. Cite earlier and later frames for a change and intermediate frames for sustained or staged behavior. Assign full when the visible evidence satisfies the full anchor. Assign partial only when the frames visibly demonstrate part of the requested behavior as described by the partial anchor. Assign unmet when the frames fail to demonstrate even partial fulfillment, including when the required evidence is obscured. Briefly describe what is visible in those frames. During-motion framing requires observable motion. Interpret angle and travel amounts qualitatively. Use a fresh session for each output and omit generator identity from its inputs.
\end{PromptText}
\end{promptbox}

\begin{promptbox}{\dimid{M3} Dynamic background control}
\begin{PromptText}
Evaluate M3 dynamic background control from the supplied ordered frames, display times, source prompt and two case-specific criteria. Inspect changes relative to scene landmarks. A measures the requested temporal action. B measures the location and spatial extent of that action and preservation of designated still objects. Rate common camera drift under M1 and loop-boundary continuity under M6; here judge only relative background motion and its spatial control. For each criterion describe the visible cross-frame change, cite at least two distinct one-based frame indices, and assign exactly one rating: full, partial or unmet. Award partial only for visible partial execution. If there is no evidence of even partial fulfillment, assign unmet. Use independent sessions and withhold generator identity.
\end{PromptText}
\end{promptbox}

\begin{promptbox}{\dimid{M4} Subject and local motion control}
\begin{PromptText}
Evaluate M4 subject and local motion control. Use the ordered output frames, their display times, the original prompt and the case rubric. Look for visible relative motion, actor and body-part assignment, contact changes and the result of the action. Allow natural secondary motion and the requested style. A still pose or a moving camera alone cannot demonstrate a requested action. Compare multiple frames for each judgment. Report exactly one rating per criterion: full, partial or unmet. Use partial only for visible partial fulfillment; if even that is not demonstrated, use unmet and describe the evidence. Give a short observation and at least two distinct one-based evidence frame indices. Apply visible left/right conventions from the prompt and assess amplitude qualitatively. Keep the model that generated the frames anonymous.
\end{PromptText}
\end{promptbox}

\begin{promptbox}{\dimid{M5} Motion continuity}
\begin{PromptText}
Score each internal transition of the delivered GIF in playback order. Use all displayed frames, their durations, the original prompt and the case notes. For N frames assess 1→2 through N−1→N. Loop closure belongs to M6.

| Criterion | Pass (1) | Fault (0) |
|---|---|---|
| Motion continuity across the transition | The visible pose, position and phase progress coherently with the surrounding motion and the requested timing. A supported hold, reversal, impact, reveal, cut or abrupt change of pace can pass. | A visible jump or reset breaks the trajectory, an unexplained backstep reverses ongoing motion, or a freeze interrupts a passage requiring motion. Identify the affected subject and what changed across these two frames. |

Use adjacent context to locate each fault. Assign each affected boundary once even when several objects or symptoms are involved. A missing story beat, incorrect angle or appearance change alone does not establish a temporal fault. For a completely frozen required action, mark the boundaries on which motion should progress. A requested fixed camera or static foreground can coexist with coherent motion elsewhere. Use the timing and sampling density of the actual GIF. An intentional change of scene is eligible to pass.

Return one verdict per internal transition in playback order, pass or fault. For each fault, report the one-based end-frame index, fault type and visible evidence. Identify the bounds of the primary motion region specified in the case notes, over its visible path in the sequence. Use the whole canvas for shot-wide motion. The region is selected from the original frames before computing interpolation errors.
\end{PromptText}
\end{promptbox}

\begin{promptbox}{\dimid{M6} Loop continuity}
\begin{PromptText}
Grade one criterion: does the requested motion continue naturally across the loop junction? Full (100): coherent continuation, including a supported hold or reversal. Partial (50): the action continues with a visible small hitch. Unmet (0): an obvious break/reset or a completely frozen rendition of required motion. Base the decision on the wrap in its timed local context. Cite the moving element and the visible change. Use the rest of the sequence to interpret action, phase and timing.
\end{PromptText}
\end{promptbox}

\begin{promptbox}{\dimid{S1} Frame-budget adaptation}
\begin{PromptText}
S1 — Frame-budget adaptation. Judge how the visible action is allocated across the delivered frames. For each criterion return full, partial, or unmet with a concrete observation and one-based evidence frames. Cite at least two distinct frame indices when available. For expansion, consider each transition separately. Look for distinct intermediate states that advance that transition. Accept any internal position for B and any coherent timing consistent with the request. Repeated endpoints and an instantaneous cut alone are unmet. For compression, accept different allocations of compatible actions. Check whether concurrent details are legible and causally distinct states can still be distinguished in playback order. Grade visible content even if the frame count is wrong. The scorer applies the frame-count gate separately.
\end{PromptText}
\end{promptbox}

\begin{promptbox}{\dimid{S2} Event completeness and ordering}
\begin{PromptText}
For each listed event independently report all original one-based frames with positive visual evidence, including alternate occurrences. Use neighboring frames to identify motion and assign the frame showing the event or arrival, and include a short concrete observation. Return an empty evidence_frames list when the event is absent. A later outcome alone does not establish an earlier action. Report events even when mistimed, at the wrong endpoint, or out of order. The program checks order, frame anchors and loop phase. Repeated frames of a held pose can evidence a state; repeated occurrences such as two separate hops must each have a distinct occurrence, not different frames of the same hop.
\end{PromptText}
\end{promptbox}

\begin{promptbox}{\dimid{S3} Frame cropping quality}
\begin{PromptText}
Compare every decoded frame with its intended panel on the generated sprite sheet and its recorded crop rectangle. Inspect all four edges. Return one verdict for each displayed frame in playback order. Use `extraction` when the crop removes visible panel content, includes a separator or a neighboring panel fragment, or introduces an unintended framing shift. Use `pass` when the frame faithfully reproduces the intended panel, including a panel whose source composition already clips the subject. Respect requested framing, entrances, exits and camera motion.

For every extraction verdict, identify the affected frame and edge and describe what the crop changed relative to the sheet. Group frames only when the finding applies to each listed frame. Cite an adjacent comparison frame for a framing shift. A minor flaw leaves the requested action readable. A major flaw hides required action information or introduces a conspicuous foreign fragment. When all frames pass, return their verdicts and an empty defects list.
\end{PromptText}
\end{promptbox}

\begin{promptbox}{\dimid{R1} Reference adherence}
\begin{PromptText}
Compare retained features with the supplied source at corresponding visible poses. Rate each criterion full, partial or unmet. Cite locally numbered source and output frames. For retained timing, use decoded durations and corresponding source action phases. Respect the reference role and requested changes.
\end{PromptText}
\end{promptbox}

\begin{promptbox}{\dimid{R2} Edit success}
\begin{PromptText}
Assess the requested edit on its designated target, over the requested frames. Cite locally numbered source and output frames to show the change. An unchanged copy earns unmet on every edit criterion. Use R1 to assess unrelated properties that should be retained.
\end{PromptText}
\end{promptbox}

\begin{promptbox}{\dimid{R4} Photorealistic fidelity}
\begin{PromptText}
Judge photographic plausibility in the delivered output frames. For each criterion select full, partial or unmet and cite the output frame numbers and the visible region that support the rating. Judge the appearance at the delivered scale, accounting for occlusion, viewpoint, depth of field and intentional motion blur. Base deductions on visible evidence.
\end{PromptText}
\end{promptbox}

\begin{promptbox}{\dimid{R5} Cross-frame consistency}
\begin{PromptText}
Judge cross-frame visual consistency from the delivered GIF frames. Compare the same visible feature in at least two distinct output frames and cite their one-based indices for each rating. Explain its persistence or identify the visible change. Follow each feature through viewpoint, occlusion and reappearance. Allow changes motivated by the request or scene. A consistent departure from the source or prompt can still be internally consistent. Rate only properties comparable in the output. If a named detail is absent throughout, compare an equivalent visible feature of the depicted subject or setting. A single delivered frame earns unmet on both criteria.
\end{PromptText}
\end{promptbox}

\begin{promptbox}{\dimid{H1} Frame-budget completion}
\begin{PromptText}
Use the requested display slots in a single pass through the GIF. The slot map gives the one-based decoded output frame visible at each requested midpoint. A null entry falls outside delivered playback and receives zero automatically. Return one judgment for each mapped slot in order. Cite what is visible in that slot. Adjacent frames can clarify direction or contact.

For content expansion, use the numbered state at the same slot in the original request. Award full for the requested visible state, partial for a recognizable but incomplete state, and unmet for an absent, wrong or misplaced state. A state shown only in a different slot earns no credit for this slot.

For sampling density, use the family motion anchors across all tiers. Assess slot one against the opening pose. For each later slot compare the target with the preceding slot, in the context of the surrounding trajectory. Award full for a clear, appropriate new sample of the requested motion, including subtle but visible progress, or a brief hold justified by the described motion. Award partial when the frame visibly advances the requested motion but reaches only part of the expected change. Award unmet for padding, a repeated pose without a justified hold, unrelated jitter, or a state contrary to the requested trajectory. Apply the requested closing state at the final slot. Easing and a legitimate reversal can yield small displacements. Reaching the endpoint early and padding the remainder only earns endpoint-arrival credit once.
\end{PromptText}
\end{promptbox}

\paragraph{Example.}
The box below gives the request for the general case \texttt{general\_020} from GPT Image 2.6 (Codex) used directly.
The GIF has eight frames, and seven dimensions apply: M1, M4, M5, M6, S2, R5, and S3.
The shared instructions of each dimension are replaced by its ID in brackets.

\begin{promptbox}{Request for \texttt{general\_020}}
\begin{PromptText}
Evaluate the GIF for general_020. Attachments 1 through 8 are the decoded frames in playback order. Attachment 9 is the generated sprite sheet, used only for S3 attribution. Display durations in ms in the same order: [200, 200, 200, 200, 200, 200, 200, 200]. Return a separate judgment under each requested dimension key. Apply that dimension's own anchors and cite original frame indices. Use only these images and the original request. Do not call tools.

Original request:
Generate final GIF directly: exactly 8 frames, 200 ms per frame. Fixed overhead camera; atmospheric hand-painted courtyard puddle, stationary stones and leaf. Seamless loop: stagger drops at three recurring locations; dimples become expanding rings that fade away. Include ongoing rings initially and phase successive impacts for continuous repetition without clearing abruptly or reversing. Keep the puddle outline stable.

M1 — Fixed-camera stability

[M1 instructions]

{"annotation": "Fixed-camera reference regions"}

M4 — Subject and local motion

[M4 instructions]

{"criteria": [
 {"full": "Rings are already active at the start. Fresh impacts recur at three distinct spots at staggered times, with a dimple or ring visible in every frame of the loop.", "partial": "At least one fresh impact is visible, but the pattern uses a different number of spots, the impacts occur together, or there are gaps in ripple activity, including at the start.", "question": "Where and when do fresh impacts appear relative to existing rings?", "title": "Impact locations and timing", "unmet": "No fresh impact is visible anywhere in the puddle.", "criterion_id": "general_020.A"},
 {"full": "Each impact dimple becomes a ring that spreads outward from the impact point and gradually fades away.", "partial": "A dimple forms or a ring visibly expands or fades, but the sequence is incomplete. For example, a widening ring contracts again or vanishes abruptly.", "question": "How does the water surface change at and around an impact point?", "title": "Dimple and ring motion", "unmet": "No dimple visibly forms and no ring visibly expands or fades.", "criterion_id": "general_020.B"},
 {"full": "As ripples move, the stones and leaf hold their positions and the puddle outline holds its shape and position.", "partial": "Ripples visibly move, and some of the stones, leaf, or outline stay fixed while others shift or change shape.", "question": "What stays fixed relative to the courtyard while the ripples move?", "title": "Stationary surroundings", "unmet": "No ripple motion is visible, or none of the specified surroundings stays fixed during that motion.", "criterion_id": "general_020.C"}]}

M5 — Motion continuity

[M5 instructions]

{"allowed_timing": "Rings are already in progress at the start. Each site may be quiet between staggered impacts, and a new dimple may appear while older rings fade.", "fault_example": "A clearly visible expanding ring suddenly shrinks toward its impact center.", "motion": "For each of the seven internal transitions, pass if the ripple pattern continues naturally as dimples open into rings and existing rings expand from their centers and fade. Otherwise fail.", "region": "The puddle surface around all three recurring impact sites, including the visible ring edges.", "region_scope": "local"}

Return 7 entries in verdicts. Give an observation and a bounding box for the entire motion path in normalized 0..1000 coordinates, or [0,0,1000,1000] for whole scope.

M6 — Loop junction continuity

[M6 instructions]

{"criteria": [
 {"criterion": "Does the staggered ripple pattern at the puddle’s three drop sites continue naturally from the last frame to the first?", "full": "Each ripple takes a natural next step at the pace seen in neighboring frames: a dimple forms or opens into a ring, or an older ring widens or fades.", "partial": "The pattern continues, but a ring briefly stalls or makes a small jump in size or brightness at the join.", "unmet": "Rings snap back inward or clear abruptly at the join, or the ripple pattern stays frozen throughout."}]}

Inspect the cyclic window with original indices 7, 8, 1, 2. Rate only the 8 to 1 join and cite the visible motion in evidence.

S2 — Event completeness and ordering

[S2 instructions]

{"pool": "general", "events": [
 {"anchor": "first", "description": "Ripple rings are already visible and continue spreading across the loop boundary.", "earlier": [], "earlier_or_same": [], "criterion_id": "general_020.S2.1"},
 {"anchor": "any", "description": "A drop makes a small dimple at one recurring spot in the puddle.", "earlier": [], "earlier_or_same": [1], "criterion_id": "general_020.S2.2"},
 {"anchor": "any", "description": "A ring spreads outward from that dimple’s center.", "earlier": [2], "earlier_or_same": [], "criterion_id": "general_020.S2.3"},
 {"anchor": "any", "description": "The expanding ring grows faint and fades from view.", "earlier": [3], "earlier_or_same": [], "criterion_id": "general_020.S2.4"},
 {"anchor": "any", "description": "A drop dimples the water at a second recurring spot.", "earlier": [2], "earlier_or_same": [], "criterion_id": "general_020.S2.5"},
 {"anchor": "any", "description": "A drop dimples the water at the third recurring spot.", "earlier": [5], "earlier_or_same": [], "criterion_id": "general_020.S2.6"}], "free_cycle": false}

R5 — Cross-frame visual consistency

[R5 instructions]

{"criteria": [
 {"criterion_id": "form_identity", "full": "The same bends in the water’s edge line up with the same stones and leaf wherever visible. The water may stay still, or staggered dimples may produce rings that expand, overlap and fade.", "partial": "A short stretch of the edge shifts relative to a nearby stone or the leaf without a visible cause, but the overall outline is easy to match.", "question": "Can the judge trace the same puddle outline relative to the stones and leaf across frames, including from the last frame to the first?", "title": "Puddle outline", "unmet": "Major sections of the edge shift or change shape without a visible cause, making the puddle’s outline difficult to match across frames."},
 {"criterion_id": "appearance", "full": "Each stone keeps its established surface color and texture, including any mottling or brush marks. A consistent recoloring qualifies, and passing reflections may briefly veil details.", "partial": "A small patch changes tint or a few marks shift without a visible cause, but the stone’s overall finish remains recognizable.", "question": "Does the same visible stone keep the surface finish the GIF establishes for it?", "title": "Stone surface finish", "unmet": "Large areas change color or texture without a visible cause, as when a mottled stone abruptly becomes uniformly painted."}]}

S3 — Frame cropping quality

[S3 instructions]

{"source": "generated_sheet", "per_frame_verdicts": true}

Actual extraction geometry, in sheet pixels. Boxes are in row-major order, with right and bottom exclusive. {"size": [1536, 1024], "rows": 2, "columns": 4, "boxes": [[0, 0, 384, 512], [384, 0, 768, 512], [768, 0, 1152, 512], [1152, 0, 1536, 512], [0, 512, 384, 1024], [384, 512, 768, 1024], [768, 512, 1152, 1024], [1152, 512, 1536, 1024]]}
\end{PromptText}
\end{promptbox}

\section{Model Configurations}
\label{app:model_config}

\Cref{tab:model_config} lists how each image model is accessed and the settings it runs with.

\begin{table}[h]
\centering
\footnotesize
\setlength{\tabcolsep}{4pt}
\caption{Configurations of the evaluated image models. -- marks a setting that does not apply or is not set. $^\dagger$PNG for more than 16 frames and with \method. $^\ddagger$Computed for each case and passed as width and height.}
\label{tab:model_config}
\begin{tabular}{@{}lllllllll@{}}
\toprule
Model & Access & Input & Output & Resolution & Aspect ratio & Quality & Steps & Guidance \\
\midrule
GPT Image 2.6 (Codex) & Codex & Text, image & PNG & -- & -- & -- & -- & -- \\
GPT Image 2.6 Sunburst & API & Text, image & GIF$^\dagger$ & Auto & Auto & Auto & -- & -- \\
GPT Image 2.6 Flare & API & Text, image & GIF$^\dagger$ & Auto & Auto & Auto & -- & -- \\
GPT Image 2.5 Sunburst & API & Text, image & PNG & Auto & Auto & Auto & -- & -- \\
GPT Image 2.5 Flare & API & Text, image & PNG & Auto & Auto & Auto & -- & -- \\
Nano Banana 2.1 & API & Text, image & PNG & 1K & Auto & -- & -- & -- \\
Nano Banana 2 & API & Text, image & PNG & 1K & Auto & -- & -- & -- \\
Nano Banana 2 Lite & API & Text, image & PNG & 1K & Auto & -- & -- & -- \\
Nano Banana Pro & API & Text, image & PNG & 1K & Auto & -- & -- & -- \\
Qwen Image 3.0 Pro & API & Text, image & PNG & Auto & Auto & -- & -- & -- \\
Seedream 5.0 Pro & API & Text, image & PNG & 2K & Auto & -- & -- & -- \\
\midrule
Qwen Image 2.1 & Open & Text, image & PNG & Auto$^\ddagger$ & Auto$^\ddagger$ & -- & 40 & Off \\
MiniMax H3 Image & Open & Text, image & PNG & Auto$^\ddagger$ & Auto$^\ddagger$ & -- & 6 & Off \\
FLUX 3 Image Klein & Open & Text, image & PNG & Auto$^\ddagger$ & Auto$^\ddagger$ & -- & 16 & Off \\
MOSS Image SFT & Open & Text & PNG & Auto$^\ddagger$ & Auto$^\ddagger$ & -- & 50 & 3.0 \\
Krea 2 Turbo & Open & Text & PNG & Auto$^\ddagger$ & Auto$^\ddagger$ & -- & 8 & Off \\
\bottomrule
\end{tabular}
\end{table}

\paragraph{Agent model.}
\method runs \texttt{Qwen3.8-27B} on vLLM 0.33.0 in BF16 with a context length of 32{,}768 tokens.
Thinking is enabled with \texttt{xhigh} reasoning effort, and all calls sample with temperature 1.0, top-$p$ 0.95, and top-$k$ 20.
A call generates at most 20{,}480 tokens, of which thinking takes at most 16{,}384 and the answer at most 4{,}096.
The answer is a JSON object, which the controller validates against the schema of its stage.
Each input image is scaled to between 65{,}536 and 262{,}144 pixels, and a task makes at most 20 calls to the agent model.

\section{Additional Results for \method}
\label{app:agent_stats}

\subsection{Behavior and Cost}

In \Cref{tab:agent_stats}, First pass is the share of tasks whose first candidate passes its first review, and Accepted is the share whose returned GIF passes a review.
Re-crop is the number of re-crops per 100 tasks, and Regenerate is the share of tasks that render a second sheet.
Calls and Tokens are the calls to the agent model per task and the tokens it generates, thinking included.
Time is the end-to-end time per task, with the image model run through its API or on the GPUs in \Cref{app:model_config}.
Every prompt of \bench sets the display times, so no candidate is re-encoded.
Of the issues that the reviews report, 0.7\% concern the grid, 6.9\% cropping, 58.6\% content, 26.1\% motion, 7.8\% the loop, and 0.0\% timing.

\begin{table}[h]
\centering
\footnotesize
\setlength{\tabcolsep}{4pt}
\caption{Behavior and cost of \method per task on \bench.}
\label{tab:agent_stats}
\begin{tabular}{@{}lcccccccc@{}}
\toprule
& \multicolumn{4}{c}{Tasks (\%)} & & & \multicolumn{2}{c}{Time (s)} \\
\cmidrule(lr){2-5}\cmidrule(l){8-9}
Model & First pass & Accepted & Re-crop & Regenerate & Calls & Tokens (k) & Direct & \method \\
\midrule
GPT Image 2.6 Sunburst & 42.9 & 56.1 & 2.0 & 56.1 & 6.0 & 38.0 & 43.6 & 205.1 \\
GPT Image 2.6 Flare & 29.8 & 42.4 & 8.8 & 66.3 & 6.4 & 40.4 & 26.1 & 138.5 \\
GPT Image 2.5 Sunburst & 31.7 & 50.2 & 3.9 & 67.3 & 6.3 & 38.8 & 46.3 & 197.0 \\
GPT Image 2.5 Flare & 33.2 & 53.2 & 5.4 & 65.4 & 6.3 & 38.8 & 36.3 & 164.3 \\
Nano Banana 2.1 & 11.2 & 21.0 & 7.8 & 86.3 & 6.9 & 45.4 & 32.2 & 141.8 \\
\midrule
Qwen Image 2.1 & 4.9 & 11.7 & 2.9 & 92.2 & 7.0 & 43.0 & 114.7 & 306.3 \\
MiniMax H3 Image & 21.0 & 35.6 & 4.9 & 76.6 & 6.6 & 40.8 & 11.7 & 103.6 \\
FLUX 3 Image Klein & 6.3 & 13.2 & 6.3 & 87.3 & 6.9 & 43.7 & 26.7 & 138.6 \\
MOSS Image SFT & 9.0 & 16.6 & 4.1 & 86.9 & 6.8 & 46.6 & 243.8 & 549.5 \\
Krea 2 Turbo & 9.0 & 13.8 & 5.5 & 88.3 & 6.9 & 43.4 & 45.7 & 174.6 \\
\midrule
Mean & 19.9 & 31.4 & 5.2 & 77.3 & 6.6 & 41.9 & 62.7 & 211.9 \\
\bottomrule
\end{tabular}
\end{table}

\subsection{Ablation on MiniMax H3 Image}
\label{app:ablation_minimax}

MiniMax H3 Image and Qwen Image 2.1 show the same pattern (\Cref{tab:ablation,tab:ablation_minimax}).
On both models, the agent contributes most by planning how the action unfolds across frames.
With one sheet per case and adaptive cropping, planning and prompt preparation (B~to~D) account for 17.96 of the 20.66 points gained in Overall on MiniMax and 8.24 of 12.27 on Qwen.
Drawing a second sheet for blind selection (B~to~C) adds less than one point on either model.
A single render guided by \method (D) outperforms this two-sample baseline (C) in all four categories on both models.
The lead in Overall is 17.21 points on MiniMax and 7.26 on Qwen.
Review and repair (D~to~E) add a further 1.70 and 2.58 points, respectively, with the largest gain in motion on both models.

\begin{table}[!ht]
\centering
\footnotesize
\setlength{\tabcolsep}{3pt}
\caption{Ablation on MiniMax H3 Image using the configurations in \Cref{tab:ablation}.}
\label{tab:ablation_minimax}
\begin{tabular*}{\textwidth}{@{\extracolsep{\fill}}clccccccc@{}}
\toprule
Group & Configuration & Sheets/case & Motion & Storyboard & Reference & Long seq. & S3 & Overall \\
\midrule
A & Direct, uniform cropping & 1.00 & 32.99 & 48.80 & 82.26 & 46.55 & 65.43 & 50.41 \\
B & Direct, adaptive cropping & 1.00 & 32.61 & 53.93 & 82.43 & 50.84 & 84.53 & 51.42 \\
C & Direct, blind selection & 2.00 & 33.79 & 54.75 & 81.70 & 51.93 & 84.33 & 52.16 \\
\midrule
D & \method, first candidate & 1.00 & 55.90 & 77.70 & 85.43 & 71.23 & 90.95 & 69.37 \\
E & \method, full workflow & 1.77 & \best{58.20} & \best{78.90} & \best{86.42} & \best{72.60} & \best{91.67} & \best{71.07} \\
\midrule
\end{tabular*}\par\nointerlineskip
\begin{tabular*}{\textwidth}{@{\extracolsep{\fill}}lccccccc@{}}
Comparison & $\mathrm{B}-\mathrm{A}$ & $\mathrm{C}-\mathrm{B}$ & $\mathrm{D}-\mathrm{B}$ & $\mathrm{D}-\mathrm{C}$ & $\mathrm{E}-\mathrm{C}$ & $\mathrm{E}-\mathrm{D}$ & $\mathrm{E}-\mathrm{A}$ \\
\midrule
Overall gain & $+1.01$ & $+0.75$ & $+17.96$ & $+17.21$ & $+18.91$ & $+1.70$ & $+20.66$ \\
95\% CI & $[0.32, 1.62]$ & $[-0.25, 1.86]$ & $[15.66, 20.30]$ & $[14.77, 19.70]$ & $[16.44, 21.40]$ & $[0.17, 3.19]$ & $[18.27, 23.13]$ \\
\bottomrule
\end{tabular*}
\end{table}

\clearpage
\suppressfloats[t]
\section{Human Evaluation}
\label{app:human_eval}

We compare the scores of \bench with human ratings on a subset of the cases.

\paragraph{Cases and GIFs.}
We sample 40 of the 205 cases by pool: 8 general, 5 camera-motion, 5 dynamic-background, 6 frame-budget, 5 image-reference, 5 GIF-edit, and 6 long-sequence cases.
Within each pool the sample covers the main case attributes, such as description tier, task type, and frame count.
For every case we take the GIFs of ten systems from \Cref{tab:main_results}.
Nine are models used directly, with Overall from 44.9 to 84.5: GPT Image 2.6 (Codex), GPT Image 2.5 Sunburst and Flare, Nano Banana 2.1 and 2 Lite, Seedream 5.0 Pro, Qwen Image 2.1, MiniMax H3 Image, and FLUX 3 Image Klein.
The tenth is MiniMax H3 Image with \method.
All ten cut their frames from a sprite sheet, so S3 applies to each of the 400 GIFs.

\begin{figure}[h]
\centering
\includegraphics[width=\textwidth]{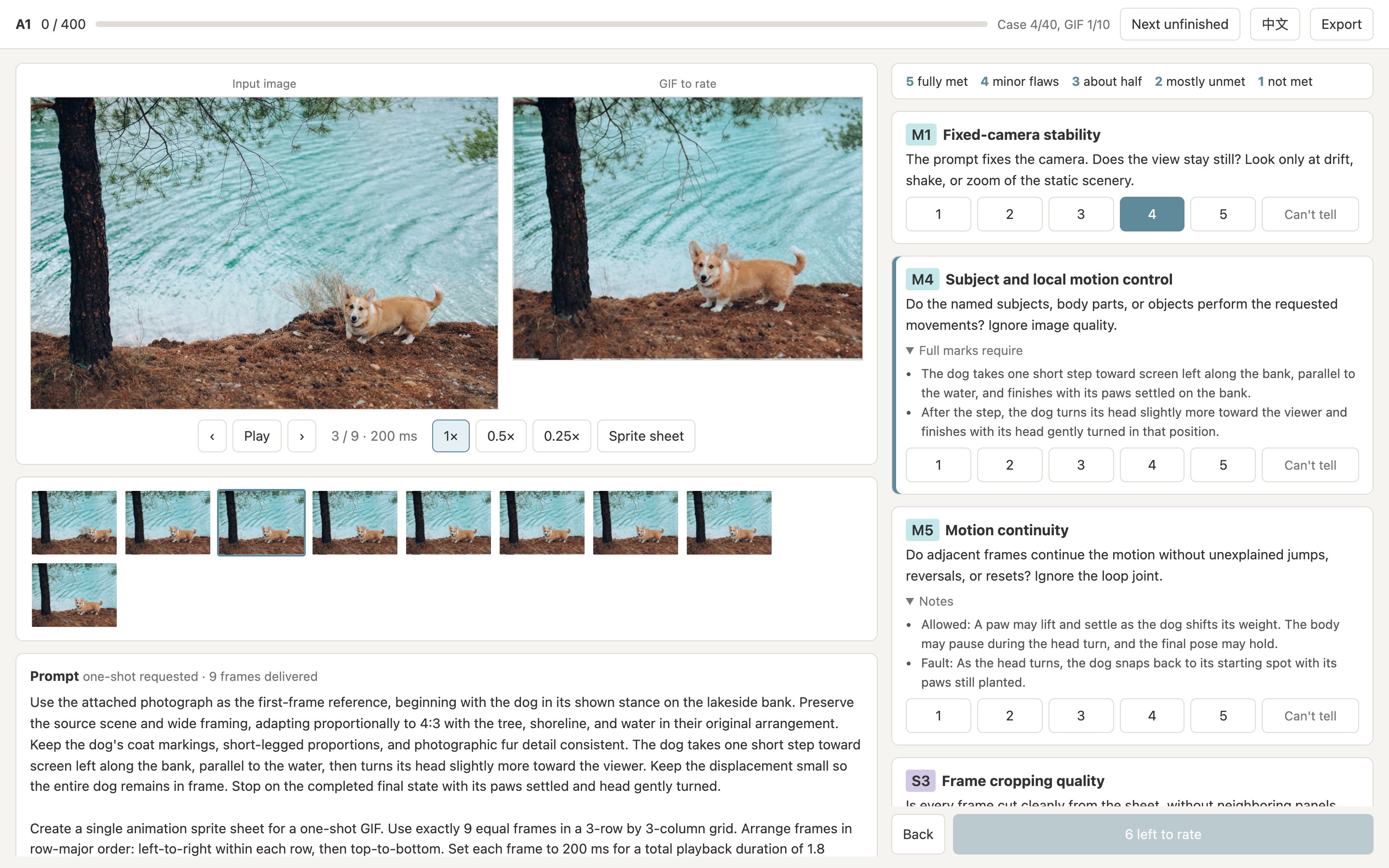}
\caption{The annotation interface on an image-reference case.}
\label{fig:human_eval_interface}
\end{figure}

\paragraph{Rating.}
Three annotators who did not take part in building \bench rate all 400 GIFs independently.
Each GIF is rated on the dimensions counted in Overall that apply to its case, which gives 6.55 dimensions per GIF and 2{,}620 ratings per annotator.
The scale has five points: 5 for fully met, 4 for minor flaws, 3 for about half met, 2 for mostly unmet, and 1 for not met.
Annotators may also answer that they cannot tell, and these answers are left out.
Each dimension is posed as a short question, and dimensions scored against case criteria also list the criteria the judge receives.
The interface (\Cref{fig:human_eval_interface}) shows the prompt and, for R1 and R2, the input image or GIF.
It plays the frames at their display times and lets annotators step through them, slow playback to 0.5$\times$ or 0.25$\times$, replay only the frames around the loop joint for M6, and open the source sprite sheet for S3.
The GIFs of a case appear one after another, and each annotator sees the cases and the GIFs within each case in a different random order, without model names.

\begin{table}[t]
\centering
\footnotesize
\setlength{\tabcolsep}{3pt}
\caption{Spearman's $\rho$ between system rankings on the 40 sampled cases. Mean averages the 14 dimensions.}
\label{tab:human_eval}
\begin{tabular}{@{}l*{16}{c}@{}}
\toprule
& \dimid{M1} & \dimid{M2} & \dimid{M3} & \dimid{M4} & \dimid{M5} & \dimid{M6} & \dimid{S1} & \dimid{S2} & \dimid{S3} & \dimid{R1} & \dimid{R2} & \dimid{R4} & \dimid{R5} & \dimid{H1} & Overall & Mean \\
\midrule
\bench vs.\ human & 0.99 & 0.94 & 0.86 & 0.95 & 0.99 & 0.96 & 0.91 & 0.93 & 0.98 & 0.90 & 0.89 & 0.85 & 0.90 & 0.94 & 0.98 & 0.93 \\
Human vs.\ human & 0.98 & 0.93 & 0.85 & 0.94 & 0.97 & 0.95 & 0.89 & 0.90 & 0.96 & 0.87 & 0.87 & 0.78 & 0.84 & 0.92 & 0.99 & 0.90 \\
\bottomrule
\end{tabular}
\end{table}

\FloatBarrier
\paragraph{Agreement.}
For a dimension $d$, let $C_d$ be the sampled cases it applies to, $r_{a,m,c}$ the rating of annotator $a$ for system $m$ on case $c$, $A_{m,c}$ the annotators who gave a rating, and $s_{m,c}$ the case score of \bench.
The human and benchmark scores of system $m$ on $d$ are
\begin{equation}
h_{m,d} = \frac{1}{\lvert C_d\rvert}\sum_{c\in C_d}\frac{1}{\lvert A_{m,c}\rvert}\sum_{a\in A_{m,c}} r_{a,m,c},
\qquad
b_{m,d} = \frac{1}{\lvert C_d\rvert}\sum_{c\in C_d} s_{m,c}.
\end{equation}
With $u_m$ and $v_m$ the ranks of $h_{m,d}$ and $b_{m,d}$ among the $M=10$ systems, their agreement on $d$ is Spearman's
\begin{equation}
\rho_d = \frac{\sum_{m=1}^{M}(u_m-\bar u)(v_m-\bar v)}{\sqrt{\sum_{m=1}^{M}(u_m-\bar u)^2\,\sum_{m=1}^{M}(v_m-\bar v)^2}}.
\end{equation}
We report $\rho_d$ for each dimension and the same correlation on Overall, which we compute from the human scores as in \Cref{tab:main_results}.
As a reference for agreement among humans, we correlate each annotator's system scores with the mean of the other two and average over the three annotators.

\paragraph{Results.}
\Cref{tab:human_eval} lists the correlations.
Across the 14 dimensions, $\rho$ between \bench and the human ratings averages 0.93 and is lowest on R4 (0.85), where the annotators also agree least (0.78).
On Overall it is 0.98.
Agreement among the annotators averages 0.90.

\section{Qualitative Examples}
\label{app:qualitative}

\begin{figure}[p]
\centering
\includegraphics[width=\textwidth]{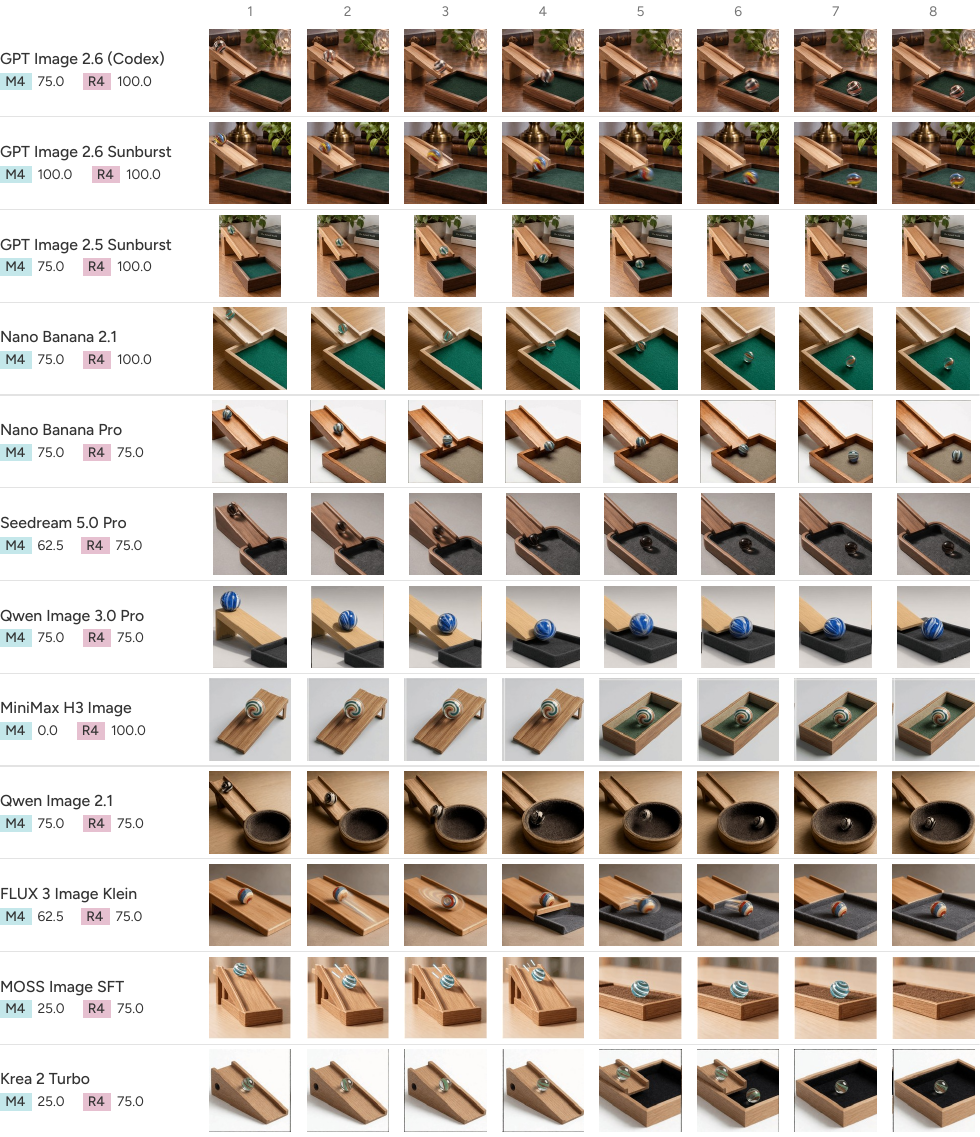}
\caption{A general case (\texttt{general\_017}): a striped glass marble rolls down a short wooden ramp, crosses its lip, and comes to rest in a felt-lined tray, seen from a fixed camera.}
\label{fig:qual_marble}
\end{figure}

\begin{figure}[p]
\centering
\includegraphics[width=\textwidth]{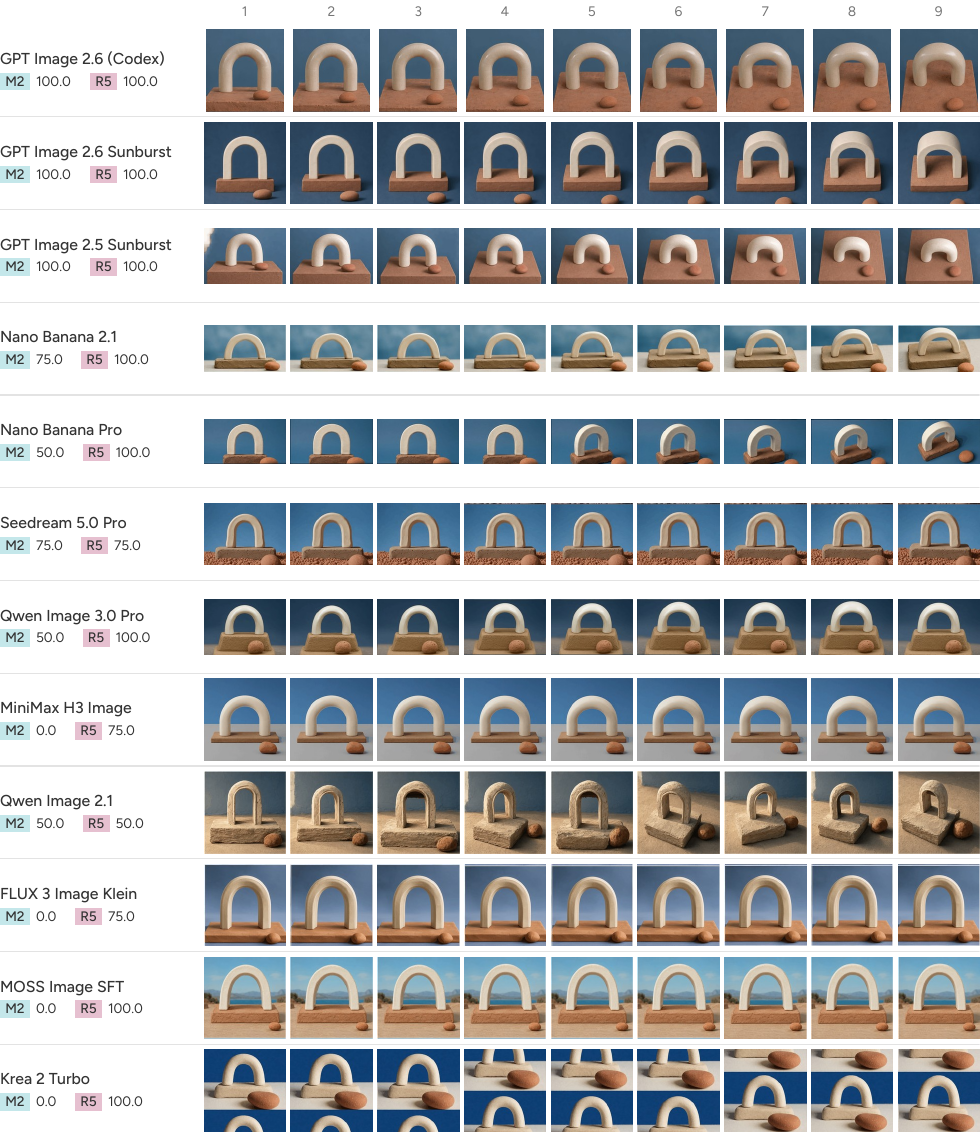}
\caption{A camera-motion case (\texttt{camera\_012}): the camera rises by a quarter of the arch's height and tilts down to keep the arch centered, so more of the top of the plinth comes into view.}
\label{fig:qual_arch}
\end{figure}

\begin{figure}[p]
\centering
\includegraphics[width=\textwidth]{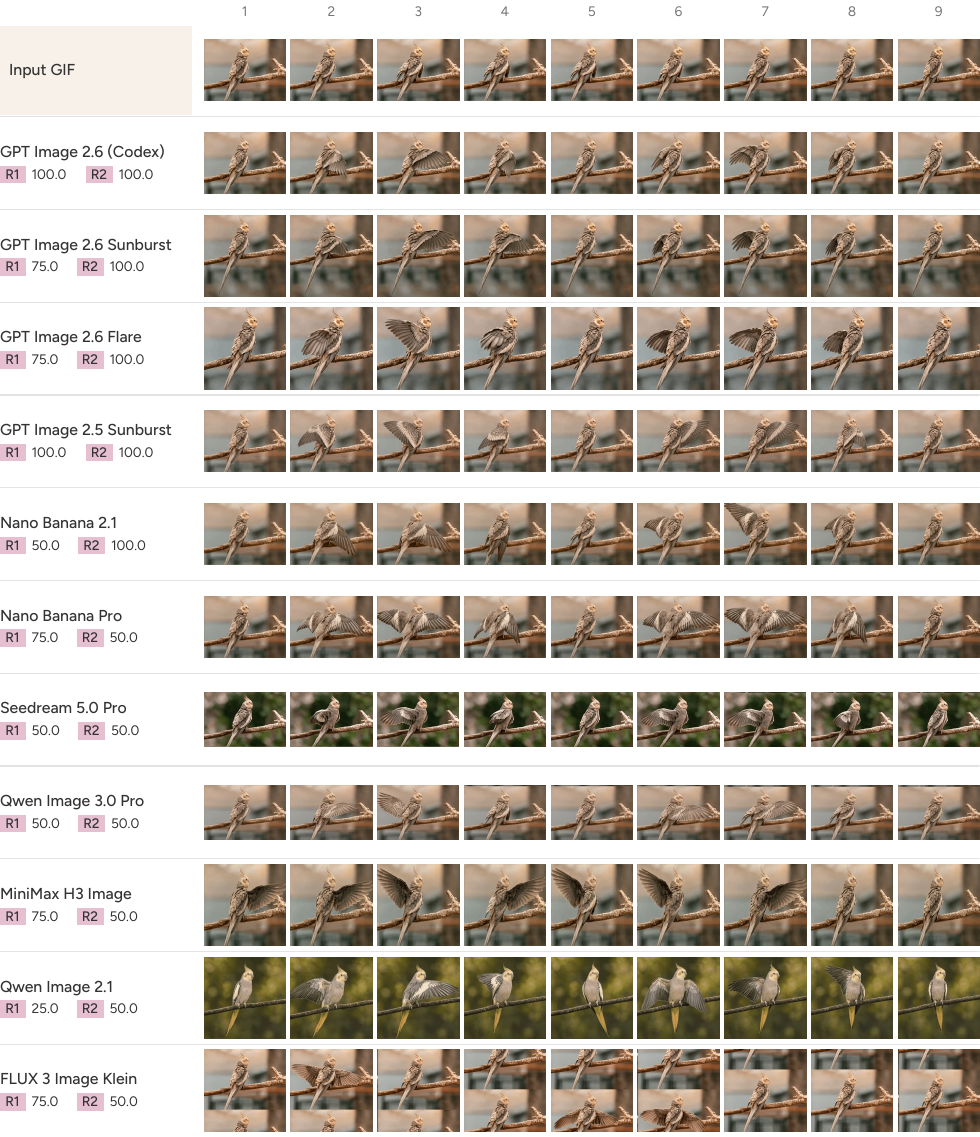}
\caption{A GIF-edit case (\texttt{gif\_edit\_009}): the cockatiel of the input GIF (first row) opens its near wing in frames 2--3, folds it by frame 5, and opens its far wing in frames 6--7, while the bird, branch, and camera stay as they are.}
\label{fig:qual_cockatiel}
\end{figure}

\begin{figure}[p]
\centering
\includegraphics[width=\textwidth]{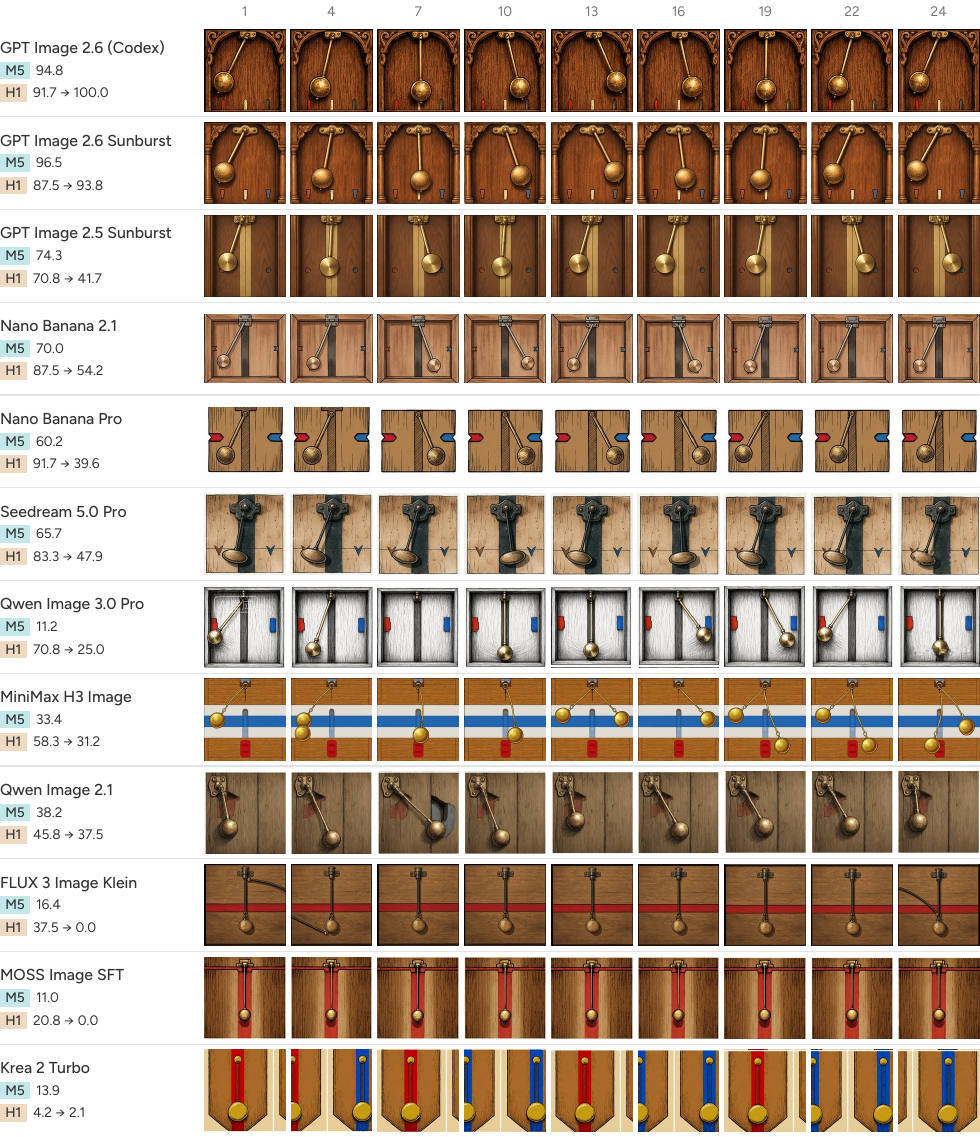}
\caption{A long-sequence case (\texttt{long\_sequence\_015}): a pendulum completes one swing cycle, from the red notch to the blue notch and back, in 24 frames of 150\,ms, of which nine are shown. H1 is given for the 12-frame version of the same motion at 300\,ms per frame (\texttt{long\_sequence\_013}) and for the 24-frame version shown.}
\label{fig:qual_pendulum}
\end{figure}

\begin{figure}[p]
\centering
\includegraphics[width=\textwidth]{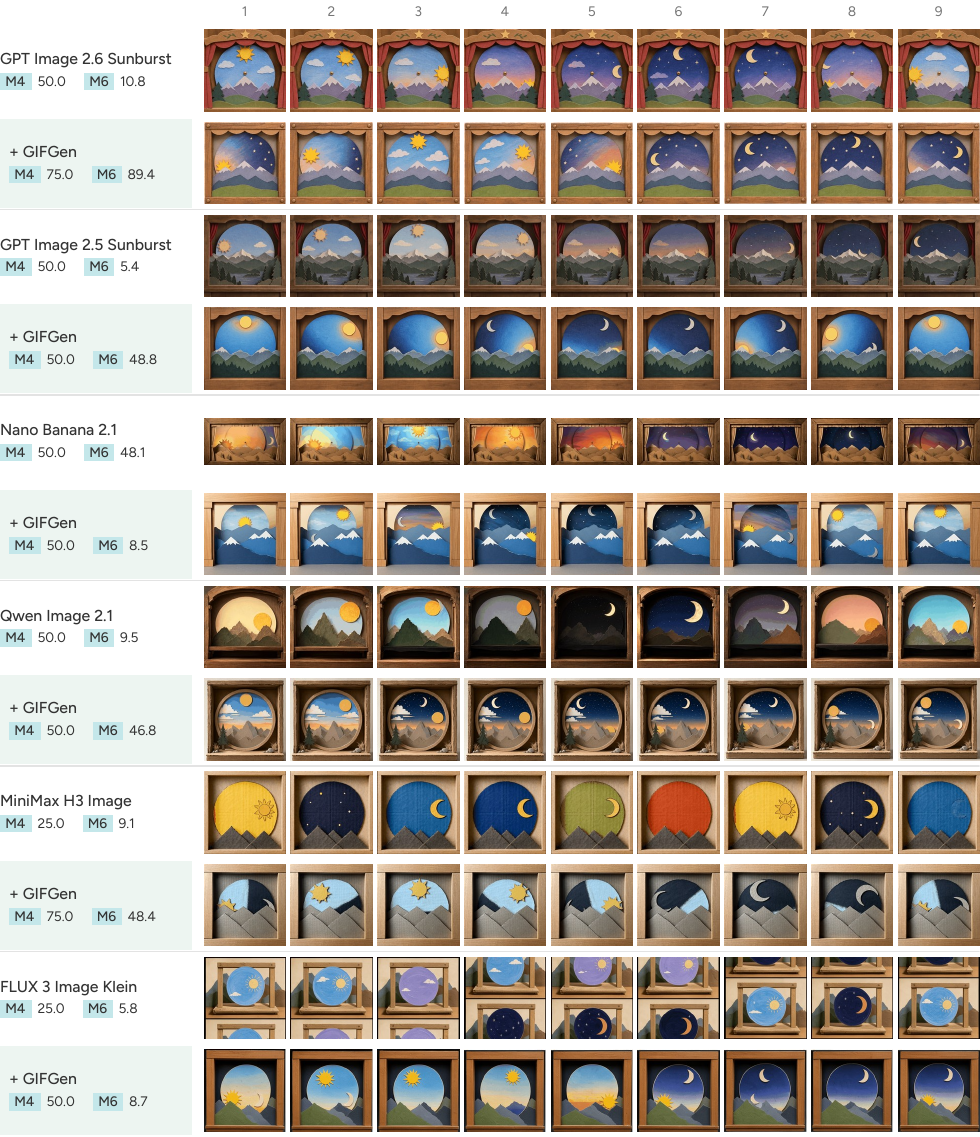}
\caption{Six models used directly and with \method on a general case (\texttt{general\_028}): in a paper theater, a painted sky disk carrying a sun and a crescent makes one full turn behind fixed mountains in a 9-frame loop.}
\label{fig:qual_gifgen_theater}
\end{figure}

\begin{figure}[p]
\centering
\includegraphics[width=\textwidth]{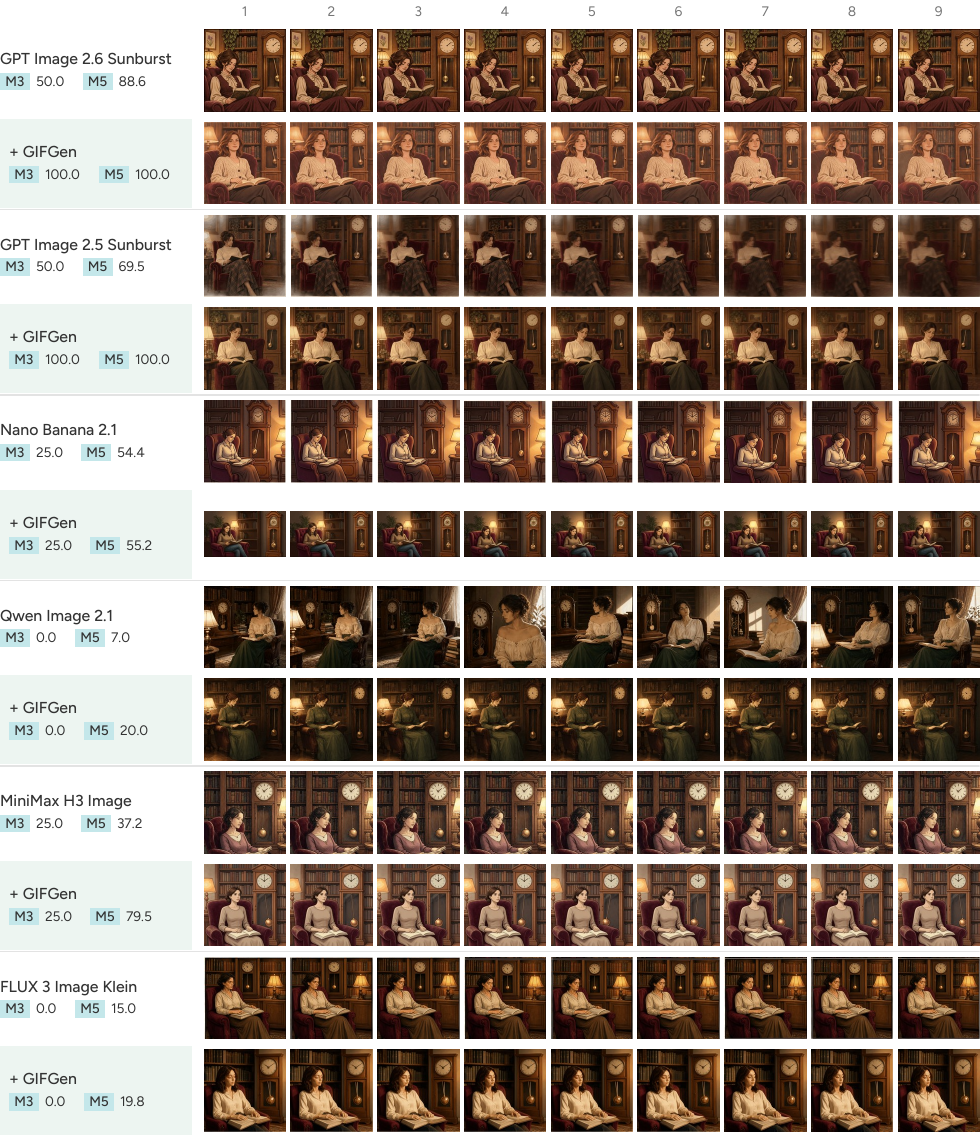}
\caption{Six models used directly and with \method on a dynamic-background case (\texttt{background\_v2\_001}): the pendulum of a clock behind a seated reader completes one oscillation in a 9-frame loop, while the reader and the camera stay still.}
\label{fig:qual_gifgen_clock}
\end{figure}

\begin{figure}[p]
\centering
\includegraphics[width=\textwidth]{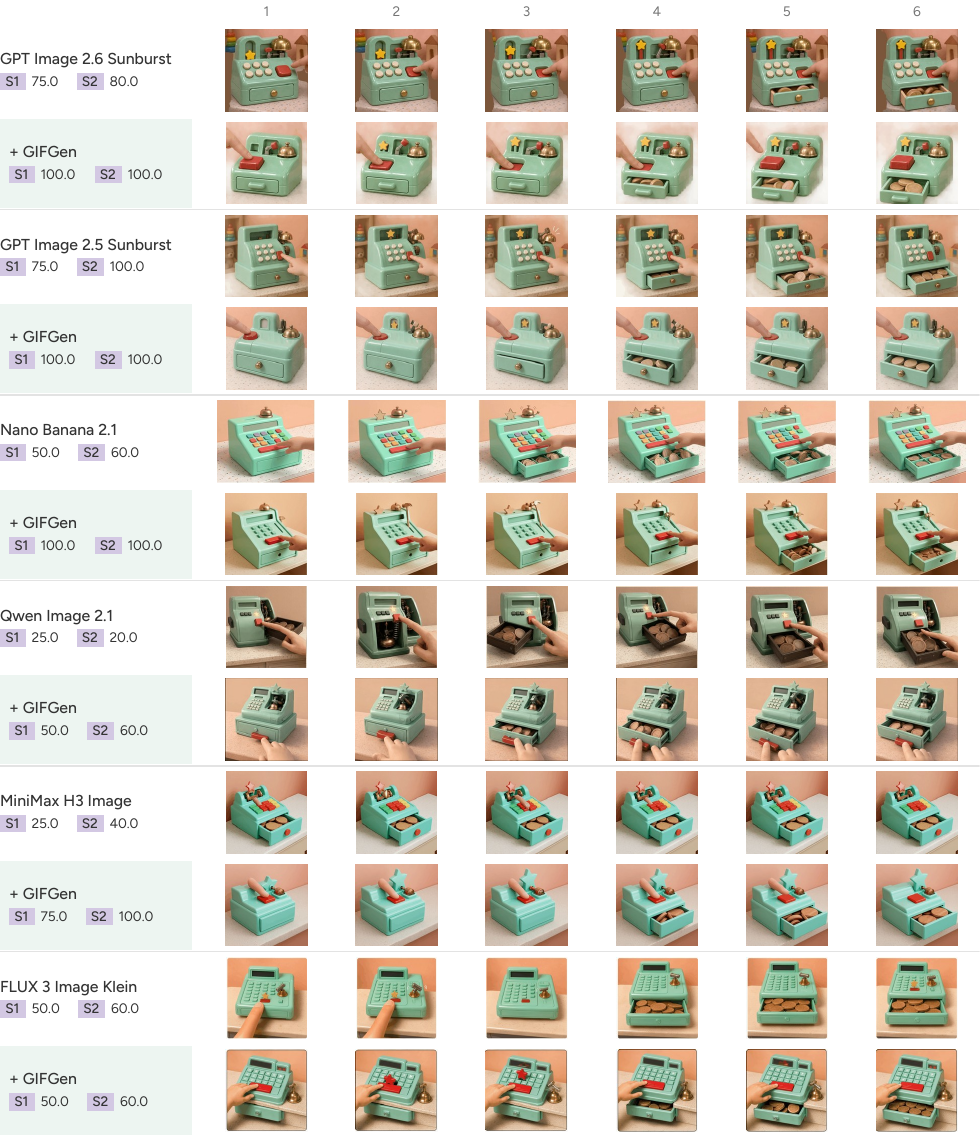}
\caption{Six models used directly and with \method on a frame-budget case (\texttt{frame\_budget\_013}): a fingertip presses the key of a toy cash register, a hammer strikes its bell, and the drawer springs open in six frames.}
\label{fig:qual_gifgen_register}
\end{figure}

\begin{figure}[p]
\centering
\includegraphics[width=\textwidth]{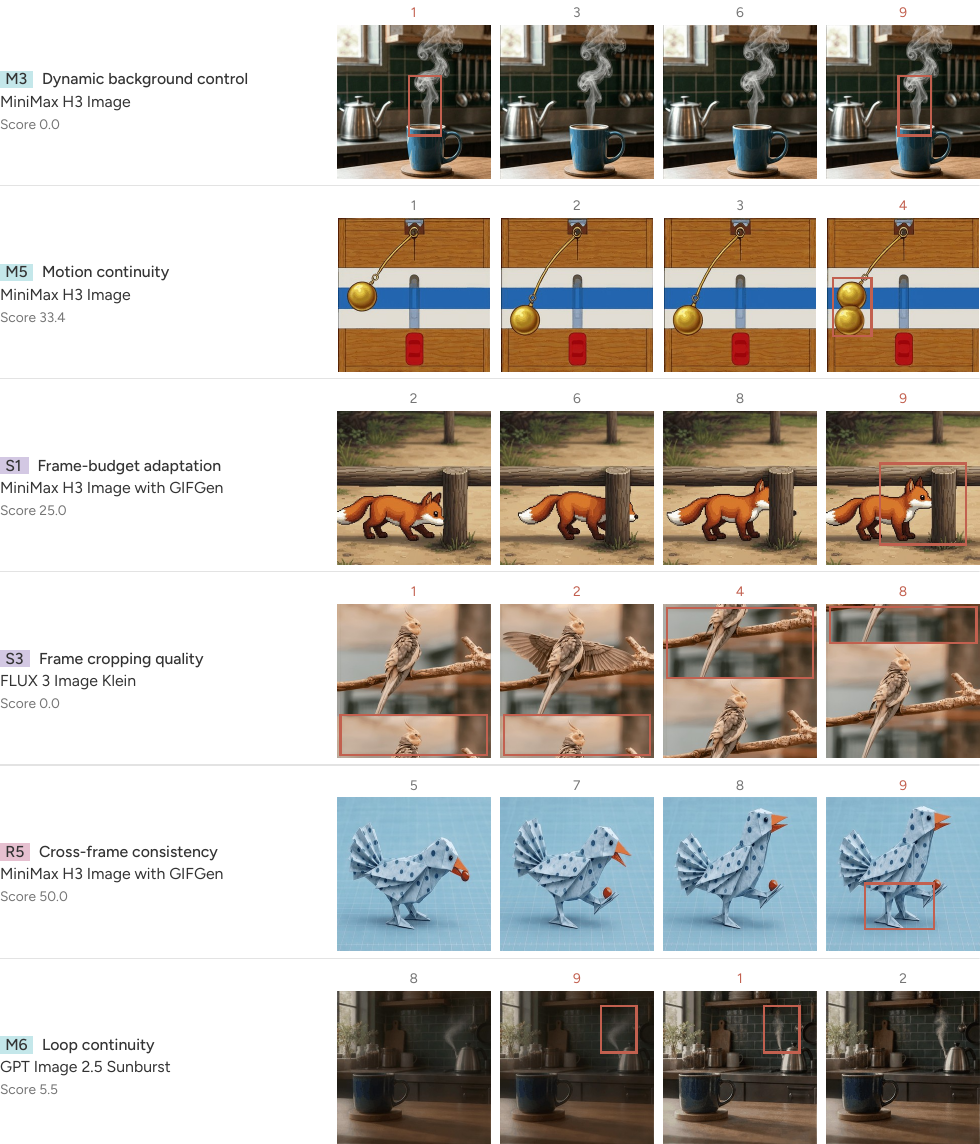}
\caption{Failures, one per row, with the evidence boxed: steam rising from the mug instead of the kettle spout (M3, \texttt{background\_v2\_002}), a second bob (M5, \texttt{long\_sequence\_015}), a fox that has not cleared the post in the last frame (S1, \texttt{frame\_budget\_005}), parts of the cells in adjacent rows (S3, \texttt{gif\_edit\_009}), a third leg (R5, \texttt{gif\_edit\_010}), and a jump from steam curving right in frame 9 to a thin vertical plume in frame 1 at the loop joint (M6, \texttt{background\_v2\_002}).}
\label{fig:qual_failures}
\end{figure}

\Cref{fig:qual_marble,fig:qual_arch,fig:qual_cockatiel,fig:qual_pendulum} show models used directly on four cases, \Cref{fig:qual_gifgen_theater,fig:qual_gifgen_clock,fig:qual_gifgen_register} compare six models used directly and with \method on three cases, and \Cref{fig:qual_failures} shows typical failures.
Rows give the scores of their GIFs on dimensions of the case, and the numbers above the frames are frame indices.

\makeatletter
\setlength{\@fptop}{0pt}\setlength{\@fpbot}{0pt plus 1fil}
\makeatother

\end{document}